\pdfoutput=1  
\documentclass[10pt,twocolumn,letterpaper]{article}

\usepackage[pagenumbers]{cvpr}   

\usepackage{bm}          
\usepackage{array}
\usepackage{longtable}
\usepackage{multirow}

\newcommand{\suppfigure}[4][\textwidth]{%
  \par\medskip
  \begin{center}\begin{minipage}{\textwidth}%
  \centering\includegraphics[width=#1]{#2}%
  \captionof{figure}{#3}\label{#4}%
  \end{minipage}\end{center}%
  \par\medskip}
\newenvironment{supptable}[2]{%
  \par\medskip
  \begin{center}\begin{minipage}{\textwidth}%
  \captionof{table}{#1}\label{#2}\par\smallskip\centering
}{%
  \end{minipage}\end{center}%
  \par\medskip}

\definecolor{cvprblue}{rgb}{0.21,0.49,0.74}
\usepackage[pagebackref,breaklinks,colorlinks,allcolors=cvprblue]{hyperref}

\def\confName{CVPR}
\def\confYear{2027}

\title{Forecasting ROI-Local Sparse 3D Geometry with Rigid Annotation Proxies}

\author{%
Shaokai Wu$^{1,2}$, \quad Xunchu Zhou$^{1,2}$, \quad Pinzhi Wang$^{2}$, \quad Bo Dong$^{2}$\\[3pt]
Yanbiao Ji$^{1}$, \quad Qiuchang Li$^{1}$, \quad Xiao Cui$^{2}$, \quad Qi Kong$^{2}$\\[3pt]
Hongtao Lu$^{1}$, \quad Yue Ding$^{1}$\\[10pt]
{\small $^{1}$Shanghai Jiao Tong University \qquad $^{2}$Zelos Technology}}

\begin{document}
\maketitle

\begin{abstract}
Trajectory forecasters typically reduce an object to future centers or boxes, whereas dense occupancy models predict substantially more than many object-centric interfaces require. We study the intervening problem of ROI-query local sparse 3D forecasting: given a tracked region of interest (ROI) and its current LiDAR points, predict the short-horizon future position of each point in that set. Because future scans do not preserve point identity, we introduce a reproducible rigid annotation proxy that transports current ROI-local points through future annotated box poses. The resulting nuScenes-derived benchmark spans the complete trainval split: 34,149 keyframes, 321,969 ROI groups, and 6,418,429 point samples. We also develop a 67,315-parameter residual-over-constant-velocity reference that learns geometric corrections through selective prediction and rigid-aware training. Across four seeds, rigid-aware weighting reduces ADE/FDE from 0.2639/0.4219 to $0.2076\pm0.0003 / 0.3235\pm0.0006$; geometry-consistency refinement reaches $0.2067\pm0.0003 / 0.3219\pm0.0005$. A same-protocol 11.75M-parameter MTP adaptation obtains 0.2417/0.3695. These results establish a measurable bridge between box-trajectory forecasting and dense 4D prediction, while retaining the explicit limitations of a rigid, annotation-defined target.

\end{abstract}

\section{Introduction}
\label{sec:intro}

\begin{figure*}[t]
  \centering
  \includegraphics[width=\textwidth]{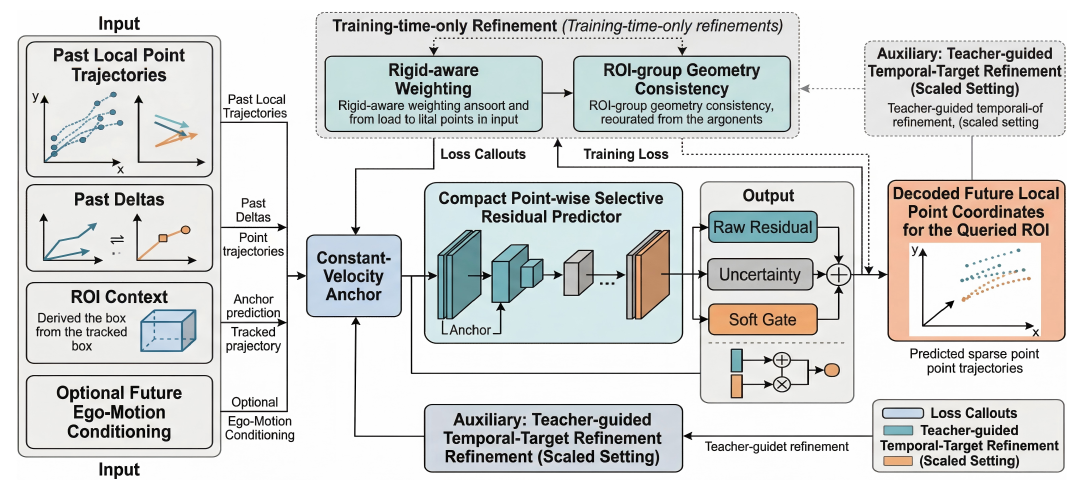}
  \caption{Task and benchmark overview. An annotated 3D track defines the ROI query, real current-frame LIDAR\_TOP points provide sparse local geometry, and future annotated box poses transport those same points to form identity-preserving, short-horizon proxy targets.}
  \label{fig:1}
\end{figure*}

Most autonomous-driving forecasters represent an agent by its future center or bounding box. This interface underlies trajectory-set and anchor-based predictors~\citep{phanminh2020covernet,chai2020multipath}, vectorized-map encoders~\citep{gao2020vectornet,liang2020lanegraph,zhou2022hivt}, and transformer or query-centric models~\citep{shi2022mtr,zhou2023querycentric,nayakanti2023wayformer}. It is effective for behavior forecasting, but discards the sparse 3D support observed within the object. Center motion alone cannot determine how off-center points move when an object rotates, and a box trajectory still leaves point-level geometry implicit. For local motion reasoning, the relevant question is therefore not only where the object goes, but also where its currently observed 3D support goes in the ego frame.

Existing formulations bracket rather than directly answer this question. Agent forecasting predicts compact center, box, or multimodal trajectories~\citep{alahi2016social,lee2017desire,gupta2018socialgan,sadeghian2019sophie}. At the other extreme, temporal BEV models~\citep{philion2020lss,li2022bevformer,hu2022stp3,fang2023tbpformer}, occupancy forecasting~\citep{agro2023implicit,wei2023surroundocc,zhang2023occformer,pan2024renderocc}, and unified driving stacks~\citep{liu2023bevfusion,jiang2023vad,hu2023planning} target substantially richer scene representations. A local, identity-preserving point target would expose geometry beyond a trajectory without requiring dense prediction of the entire future scene.

We formulate this middle layer as ROI-query local sparse 3D forecasting. Given a tracked ROI and the current LiDAR points inside it, the task predicts future positions for that same point set at 0.5, 1.0, and 1.5 seconds. The central measurement challenge is that future LiDAR scans observe different, visibility-dependent surface samples and thus provide no direct point correspondence. We resolve this ambiguity with an explicit rigid annotation proxy: express each current point in the tracked box frame and transport it through subsequent annotated box poses. The proxy preserves identity and makes evaluation reproducible, while clearly separating the task from future-surface reconstruction.

We instantiate the task on nuScenes~\citep{caesar2020nuscenes}. Tracked 3D boxes define ROI queries, real current-frame LIDAR\_TOP points supply local geometry, and annotated box poses supply proxy motion. The completed trainval construction covers all 34,149 expected keyframes and contains 6,418,429 point samples in 321,969 ROI groups, split into 5,357,135 training and 1,061,294 validation samples with no scene overlap. Figure~\ref{fig:1} summarizes the task and construction.

We complement the benchmark with a compact residual-over-constant-velocity (CV) reference family. Instead of relearning basic translation, a 67,315-parameter point-wise network predicts selective corrections to a causal CV anchor. Rigid-aware loss weighting emphasizes long-horizon, fast, and prior-disagreement cases; an optional ROI-group consistency term regularizes local geometry during training without enlarging the inference model. The shared architecture makes improvements attributable to training design rather than model scale.

The results show both nontriviality and learnability. Across four seeds, rigid-aware training lowers CV ADE/FDE from 0.2639/0.4219 to $0.2076\pm0.0003 / 0.3235\pm0.0006$, reductions of 21.3\% and 23.3\%. Geometry refinement reaches $0.2067\pm0.0003 / 0.3219\pm0.0005$. A same-protocol 11.75M-parameter MTP adaptation obtains 0.2417/0.3695. ROI-level paired bootstrap intervals remain positive, and gains grow in dynamic, distant, and strong-motion subsets rather than arising from one easy or dominant slice.

\noindent\textbf{Contributions.} First, we define an identity-preserving sparse 3D forecasting task between agent trajectories and dense future-scene prediction. Second, we construct a complete nuScenes-trainval benchmark with an auditable rigid target and explicit causal/oracle boundary. Third, we provide compact reference models and multi-seed, ROI-level, hard-regime, and observed-LiDAR evidence under one protocol. Our claims concern this annotation-proxy task; they do not assume dense surface recovery or tracker-free deployment.

\section{Related Work}
\label{sec:related}

\noindent\textbf{Forecasting benchmarks and target granularity.} Large-scale autonomous-driving datasets support center-based agent forecasting, including Argoverse~\citep{chang2019argoverse}, the Waymo Open Motion Dataset~\citep{ettinger2021waymo}, and nuScenes~\citep{caesar2020nuscenes}. The representation chosen for supervision determines what a benchmark can measure. Center displacement is insensitive to object extent and local rotation; a dense occupancy target, by contrast, entangles object motion with coverage, occlusion, and future visibility. Our fixed current-point support occupies a complementary point on this spectrum: it makes rotation and local offsets observable while holding sampling identity and cardinality constant across horizons. This is a new evaluation target built from nuScenes annotations, not a replacement split for its standard detection or prediction tasks.

\noindent\textbf{Agent trajectory forecasting.} Recurrent and adversarial models~\citep{alahi2016social,lee2017desire,gupta2018socialgan,sadeghian2019sophie}, anchor and trajectory-set methods~\citep{phanminh2020covernet,chai2020multipath,varadarajan2022multipathpp}, vectorized map encoders~\citep{gao2020vectornet,liang2020lanegraph,zhou2022hivt}, and attention-based predictors~\citep{nayakanti2023wayformer,shi2022mtr,zhou2023querycentric} forecast agent centers or box-level trajectories. Center outputs do not specify local motion under rotation; full box poses permit rigid transport when combined with current support, but standard trajectory metrics still do not evaluate that support. Our MTP adaptation bridges the protocols by recovering a box pose from its selected center trajectory and transporting ROI-local points; it is a controlled comparator, not a claim about every trajectory architecture.

Trajectory models also emphasize multimodality, map compliance, and interaction because long-horizon center location is inherently uncertain. Our short-horizon task does not remove that uncertainty, but changes its geometric resolution: each hypothesis would need to move all retained local points consistently. We use the scorer-selected MTP mode to preserve the benchmark's deterministic ADE/FDE interface. Extending the task to calibrated point-set hypotheses is an important direction, but is orthogonal to defining and validating the present target.

\noindent\textbf{Dense future-scene prediction.} Future BEV and instance prediction, occupancy forecasting, and integrated perception-planning systems model richer scene state~\citep{philion2020lss,hu2021fiery,li2022bevformer,hu2022stp3,liu2023bevfusion,fang2023tbpformer,jiang2023vad,agro2023implicit,wei2023surroundocc,zhang2023occformer,pan2024renderocc,hu2023planning}. Their native targets are dense cells, BEV features, or planning-oriented representations, whereas ours retains only current points within a queried ROI. Dense targets answer where space may be occupied, including newly visible content; our target asks where known local support moves. This narrower output isolates geometric transport from visibility completion and avoids conflating benchmark definition with the cost and assumptions of dense scene modeling. It can eventually serve as an object-level diagnostic for those systems once their outputs are converted to the same identities.

\noindent\textbf{Object queries and point dynamics.} ViP3D uses 3D agent queries for visual trajectory prediction~\citep{gu2023vip3d}; PETR, PETRv2, and StreamPETR organize 3D perception around object queries~\citep{liu2022petr,liu2023petrv2,wang2023objectcentric}. These works motivate an explicit object-centric interface, but retain trajectory or detection targets. Scene-flow methods including FlowNet3D, PointPWC-Net, and FLOT~\citep{liu2019flownet3d,wu2020pointpwc,puy2020flot}, and dynamic point-sequence models such as MeteorNet~\citep{liu2019meteornet}, operate closer to point-level motion. They generally infer displacement from both source and target scans, or learn from sequences in which later geometry is observed. Our protocol instead forecasts three unobserved horizons and evaluates fixed identities anchored in the current scan. A fair scene-flow adaptation would therefore need a causal roll-out and an explicit rule for retaining current identities. We leave that conversion to future work rather than quote off-the-shelf numbers with different information.

\section{Problem Formulation and Benchmark}
\label{sec:problem}

We derive an instance-centric benchmark from nuScenes~\citep{caesar2020nuscenes}. A tracked 3D box anchors ROI group $r$ at current keyframe $t$. Let $e_{t}$ denote the current ego frame, $b_{r,\tau}$ the box frame of the same instance at time $\tau$, $\mathbf{T}_{a \leftarrow b} \in \mathrm{SE}(3)$ a rigid transform, and $\tilde{\mathbf{u}} = [\mathbf{u}^{\top},1]^{\top}$ homogeneous coordinates. We express current-frame LIDAR\_TOP points inside the ROI in $b_{r,t}$ and subsample them to
\begin{equation}
\mathcal{P}_{r}^{t} = \{\mathbf{u}_{r,j}\}_{j=1}^{N_r}, \qquad \mathbf{u}_{r,j}\in\mathbb{R}^{3}.
\label{eq:1}
\end{equation}
We use $M = 6$ history keyframes (five temporal intervals) and $K=3$ future horizons at approximately 0.5, 1.0, and 1.5 seconds. The rigid trajectory of a retained local point, expressed throughout in the current ego frame, is
\begin{equation}
\mathbf{p}_{r,j}^{(\tau \rightarrow t)} = \Pi\big(\mathbf{T}_{e_t \leftarrow w}\,\mathbf{T}_{w \leftarrow b_{r,\tau}}\,\tilde{\mathbf{u}}_{r,j}\big),
\label{eq:2}
\end{equation}
where $\Pi(\cdot)$ keeps xyz coordinates. The past trajectory, future proxy target, and past deltas are
\begin{equation}
\begin{aligned}
\mathbf{x}_{r,j,m} &= \mathbf{p}_{r,j}^{(t-M+m \rightarrow t)}, \quad m = 1,\ldots,M,\\
\mathbf{y}_{r,j,h} &= \mathbf{p}_{r,j}^{(t+h \rightarrow t)}, \quad h = 1,\ldots,K,\\
\Delta\mathbf{x}_{r,j,m} &= \mathbf{x}_{r,j,m+1} - \mathbf{x}_{r,j,m}.
\end{aligned}
\label{eq:3}
\end{equation}
This construction preserves more motion information than a center trajectory. For two retained points, translation cancels and their target separation satisfies
\begin{equation}
\mathbf{y}_{r,j,h} - \mathbf{y}_{r,k,h} = \mathbf{R}_{r,t+h}\left(\mathbf{u}_{r,j}-\mathbf{u}_{r,k}\right),
\label{eq:4}
\end{equation}
where $\mathbf{R}_{r,t+h}$ is the rotation block of $\mathbf{T}_{e_t\leftarrow w}\mathbf{T}_{w\leftarrow b_{r,t+h}}$. Thus yaw changes alter every off-center trajectory even if box centers coincide, precisely the structure that a translation-only forecast omits. At the same time, the transform preserves pairwise distances, providing a clear expected geometry against which predictions can be audited.

Point identity remains fixed in the current box frame while the annotated pose changes. The protocol therefore asks where the current observed support would move under tracked rigid motion. Fixed identity has three practical consequences: every horizon has the same cardinality, pointwise displacement metrics are well-defined, and evaluation does not reward a method merely for matching whichever surface happens to be visible later. Every current point has a unique target even when a future scan observes a different subset; observed future LiDAR is consequently a boundary diagnostic rather than correspondence ground truth.

\noindent\textbf{Causal input and oracle supervision.} Annotation tracks play two distinct roles. At inference, the main no-ego models receive an ROI query, box size, current points, and motion history computed only from current or earlier poses. At training and evaluation, future poses construct $\mathbf{Y}_{r,j,1:K}$ but are never model inputs. The point history is itself an annotation-propagated rigid history, not correspondence between raw past scans; box-center velocity and yaw rate use only past and current poses. Centered or future-looking object velocities are excluded. Appendix Table 19 and Figure 11 separately label an optional planner-style variant that receives future ego-motion deltas. This separation makes the annotation oracle auditable without confusing target construction with future-state conditioning.

\noindent\textbf{Proxy semantics.} The rigid target intentionally factors out visibility and changing LiDAR sampling, but inherits annotation center and yaw error. It also cannot represent articulation, non-rigid deformation, self-occlusion, or newly visible surfaces. We therefore evaluate an annotation-defined local-motion proxy rather than claiming observed future surface ground truth. Section~\ref{sec:limitations} returns to these implications.

Each retained point is one sample and retains its ROI identity $r$. Its inputs comprise the past trajectory $\mathbf{X}_{r,j,1:M}$, past increments $\Delta\mathbf{x}_{r,j,1:M-1}$, and ROI context
\begin{equation}
\mathbf{c}_{r} = [\mathbf{s}_{r};\mathbf{v}_{r}] \in \mathbb{R}^{6},
\label{eq:5}
\end{equation}
where $\mathbf{s}_{r}$ is box size and $\mathbf{v}_{r}$ is current box-center velocity in the current ego frame. We further provide the pointwise CV prior
\begin{equation}
\begin{aligned}
\mathbf{v}_{r,j}^{cv} &= \frac{\sum_{m=M-W}^{M-1} q_{r,j,m}\,\Delta\mathbf{x}_{r,j,m}}{\sum_{m=M-W}^{M-1} q_{r,j,m}},\\
\mathbf{b}_{r,j,h}^{cv} &= \mathbf{x}_{r,j,M} + h\,\mathbf{v}_{r,j}^{cv}, \quad h = 1,\ldots,K,
\end{aligned}
\label{eq:6}
\end{equation}
where $q_{r,j,m}\in\{0,1\}$ is a validity mask and $W = 2$. Filtering leaves every released sample with a fully valid window, but the masked expression matches the implementation. Optional planned ego-motion deltas occur only in explicitly marked appendix variants; offline nuScenes poses instantiate these planner-style inputs, not future LiDAR or object states.

The construction covers all 34,149 expected LIDAR\_TOP keyframes and yields 6,418,429 point samples in 321,969 ROIs. The official scene split assigns 5,357,135 samples to training and 1,061,294 to validation; no scene, ROI, or point crosses the split. We measure pointwise 3D average and final displacement errors:
\begin{equation}
\begin{aligned}
\mathrm{ADE} &= \frac{1}{Z}\sum_{r,j,h} m_{r,j,h}\,\|\hat{\mathbf{y}}_{r,j,h}-\mathbf{y}_{r,j,h}\|_{2},\\
\mathrm{FDE} &= \frac{1}{Z_{K}}\sum_{r,j} m_{r,j,K}\,\|\hat{\mathbf{y}}_{r,j,K}-\mathbf{y}_{r,j,K}\|_{2},
\end{aligned}
\label{eq:7}
\end{equation}
where $m_{r,j,h}$ is the future-validity mask and each normalizer counts its valid terms. We also report symmetric mean nearest-neighbor (Chamfer) distance per ROI and horizon, averaged over valid groups and horizons. ADE/FDE are point-weighted to match the prediction unit. Because points within an ROI are correlated, key comparisons additionally use paired bootstrap intervals with the ROI as the resampling unit. Fixed metadata define supporting slices: speed $>0.5\,\mathrm{m/s}$ for dynamic ROIs, nuScenes visibility $\leq 2$ for low visibility, and above-median validation xy range for far ROIs.

\section{Methodology}
\label{sec:method}

\subsection*{Residual-over-CV Point Prediction}

For a point-level sample $(r,j)$, let
\begin{equation}
\begin{aligned}
\mathbf{X}_{r,j} &= [\mathbf{x}_{r,j,1};\ldots;\mathbf{x}_{r,j,M}],\\
\Delta\mathbf{X}_{r,j} &= [\Delta\mathbf{x}_{r,j,1};\ldots;\Delta\mathbf{x}_{r,j,M-1}],
\end{aligned}
\label{eq:8}
\end{equation}
and form normalized feature vector $\phi_{r,j}$ from $\overline{\mathbf{X}}_{r,j}$, $\Delta\mathbf{X}_{r,j}$, ROI context, and the CV prior. All normalization statistics are fit on training data. Direct coordinate regression must learn both the dominant translation and smaller deviations from it. We instead expose translation through the CV anchor and learn the normalized target residual
\begin{equation}
\boldsymbol{\delta}_{r,j,h}^{\star,n} = \mathcal{N}_{y}\big(\mathbf{y}_{r,j,h}-\mathbf{b}_{r,j,h}^{cv}\big).
\label{eq:9}
\end{equation}
The main interface contains current-frame coordinates along the fixed local-point history, past increments, current box size and center velocity, and the pointwise CV anchor. It contains neither future object state nor future sensor data. Optional ego deltas and cached visual features are evaluated only as separately labeled appendix side-signal studies.

The compact predictor is a shared point-wise multilayer perceptron with 67,315 inference parameters. It returns residual, uncertainty, and gate heads:
\begin{equation}
\big(\boldsymbol{\mu}_{r,j,1:K},\,\boldsymbol{\ell}_{r,j,1:K},\,a_{r,j,1:K}\big) = f_{\theta}(\phi_{r,j}),
\label{eq:10}
\end{equation}
where $\boldsymbol{\mu}_{r,j,h}$ is a raw residual mean, $\ell_{r,j,h}$ its predicted log-variance, and $a_{r,j,h}$ a gate logit. A soft scale then modulates each residual:
\begin{equation}
\begin{aligned}
g_{r,j,h} &= \sigma(a_{r,j,h}), \quad s_{r,j,h} = 0.5 + 0.5\,g_{r,j,h},\\
\hat{\boldsymbol{\delta}}_{r,j,h}^{n} &= s_{r,j,h}\,\boldsymbol{\mu}_{r,j,h},\\
\hat{\mathbf{y}}_{r,j,h} &= \mathbf{b}_{r,j,h}^{cv} + \mathcal{N}_{y}^{-1}\big(\hat{\boldsymbol{\delta}}_{r,j,h}^{n}\big).
\end{aligned}
\label{eq:11}
\end{equation}
The lower bound prevents the correction branch from collapsing while still permitting attenuation. To couple selection with both correction size and confidence, the gate receives shared hidden state $\mathbf{Z}_{r,j}$, raw residual, residual magnitude, and mean log-variance:
\begin{equation}
\begin{aligned}
\bar{\ell}_{r,j,h} &= \tfrac{1}{3}\,\mathbf{1}^{\top}\boldsymbol{\ell}_{r,j,h},\\
\boldsymbol{\psi}_{r,j,h}^{g} &= [\mathbf{z}_{r,j};\,\boldsymbol{\mu}_{r,j,h};\,\|\boldsymbol{\mu}_{r,j,h}\|_{2};\,\bar{\ell}_{r,j,h}],\\
a_{r,j,h} &= g_{\theta}(\boldsymbol{\psi}_{r,j,h}^{g}).
\end{aligned}
\label{eq:12}
\end{equation}

\begin{figure}[t]
  \centering
  \includegraphics[width=\columnwidth]{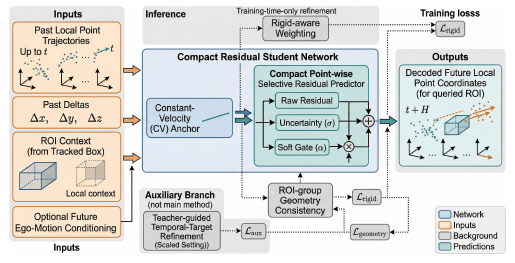}
  \caption{Compact method overview. The inference path predicts gated residuals over a pointwise CV prior from current-task signals, while rigid-aware weighting and ROI-group geometry consistency are training-only refinements.}
  \label{fig:2}
\end{figure}

The two auxiliary heads have distinct functions: log-variance supports heteroscedastic regression and calibration, whereas the gate learns when correction improves upon CV. Since CV already handles many near-static ROIs, this factorization directs capacity toward rotation, acceleration, and other local deviations rather than basic transport.

The network remains point-wise at inference. ROI identities support batching, grouped metrics, bootstrap inference, and the optional training loss below, but no message passing occurs between points. Consequently, Selective Residual, Rigid-Weighted Residual, and Rigid+Geometry Residual all deploy exactly the same 67,315-parameter model. This controlled design answers a useful benchmark question: given only each point's causal history, ROI context, and CV anchor, does learnable residual structure remain? Larger ROI or scene encoders can build on this reference without being necessary to establish the task.

\subsection*{Rigid-Aware Training Refinements}

The variants differ only at training time. First, we compare the pointwise CV anchor with a rigid-box-motion prior
\begin{equation}
\mathbf{b}_{r,j,h}^{rigid} = \mathbf{c}_{r,t} + h\,\bar{\mathbf{v}}_{r} + \mathbf{R}(\theta_{r,t}+h\,\bar{\omega}_{r})\,\mathbf{u}_{r,j},
\label{eq:13}
\end{equation}
where $\bar{\mathbf{v}}_r$ and $\bar{\omega}_{r}$ are estimated causally from recent box poses. Their disagreement identifies points for which translation alone poorly approximates rigid motion. We combine this signal with horizon and speed:
\begin{equation}
\begin{aligned}
\eta_{h} &= \frac{h-1}{K-1}, \quad d_{r,j,h}^{rigid} = \|\mathbf{b}_{r,j,h}^{rigid}-\mathbf{b}_{r,j,h}^{cv}\|_{2},\\
\xi_{r,j,h}^{rigid} &= \mathrm{clip}\!\left(\frac{d_{r,j,h}^{rigid}}{\epsilon_{w}+\frac{1}{K}\sum_{h'=1}^{K} d_{r,j,h'}^{rigid}}-1,\,0,\,2\right),\\
\xi_{r}^{speed} &= \mathrm{clip}(\|\mathbf{v}_{r}\|_{2},\,0,\,v_{\max}),
\end{aligned}
\label{eq:14}
\end{equation}
and the final training weight is
\begin{equation}
\begin{aligned}
w_{r,j,h} = \mathrm{clip}\Big(&(1+\lambda_{h}\eta_{h})(1+\lambda_{r}\xi_{r,j,h}^{rigid})\\
&\cdot(1+\lambda_{s}\xi_{r}^{speed}),\,1,\,w_{\max}\Big).
\end{aligned}
\label{eq:15}
\end{equation}
We use $v_{\max} = 2.5$; $\epsilon_w > 0$ handles the static-prior $0/0$ case. Clipping prevents a small hard subset from dominating, while the multiplicative form emphasizes samples that are late-horizon, fast, or poorly served by translation-only CV. The weight is discarded at inference.

Second, points in an ROI share one rigid local geometry even though the predictor operates point-wise. For valid set $S_{r,h}$, we remove group translation and penalize mismatch between centered predictions and targets:
\begin{equation}
\begin{aligned}
\bar{\hat{\mathbf{y}}}_{r,h} &= |S_{r,h}|^{-1}\sum_{j\in S_{r,h}}\hat{\mathbf{y}}_{r,j,h},\\
\bar{\mathbf{y}}_{r,h} &= |S_{r,h}|^{-1}\sum_{j\in S_{r,h}}\mathbf{y}_{r,j,h},\\
\hat{\mathbf{d}}_{r,j,h} &= \hat{\mathbf{y}}_{r,j,h}-\bar{\hat{\mathbf{y}}}_{r,h},\\
\mathbf{d}_{r,j,h} &= \mathbf{y}_{r,j,h}-\bar{\mathbf{y}}_{r,h},
\end{aligned}
\label{eq:16}
\end{equation}
\begin{equation}
\mathcal{L}_{geom} = \frac{1}{Z_{geom}}\sum_{\substack{r,h\\|S_{r,h}|\geq P_{\min}}}\sum_{j\in S_{r,h}} w_{r,j,h}\,\rho_{\beta_{g}}\big(\hat{\mathbf{d}}_{r,j,h}-\mathbf{d}_{r,j,h}\big).
\label{eq:17}
\end{equation}
Here $P_{\min} = 3$ for the geometry variant. Centering makes the term sensitive to relative arrangement rather than duplicating translation error. It supplies group-level supervision during training while leaving point-wise inference unchanged.

\subsection*{Training Objective and Model Family}

The full objective combines residual regression, raw-residual supervision, heteroscedastic uncertainty, calibration, velocity consistency, gate supervision, sparsity, and optional geometry consistency:
\begin{equation}
\begin{aligned}
\mathcal{L} ={}& \lambda_{l1}\mathcal{L}_{res} + \lambda_{raw}\mathcal{L}_{raw} + \lambda_{nll}\mathcal{L}_{nll}\\
&+ \lambda_{cal}\mathcal{L}_{cal} + \lambda_{vel}\mathcal{L}_{vel} + \lambda_{gate}\mathcal{L}_{gate}\\
&+ \lambda_{sp}\mathcal{L}_{sp} + \lambda_{geom}\mathcal{L}_{geom}.
\end{aligned}
\label{eq:18}
\end{equation}
The terms regularize different parts of selective prediction. $\mathcal{L}_{res}$ applies Smooth-$L_{1}$ to the gated residual, while $\mathcal{L}_{raw}$ directly supervises the unscaled mean so that gate attenuation cannot starve the residual head. $\mathcal{L}_{nll}$ trains heteroscedastic log-variance and $\mathcal{L}_{cal}$ aligns predicted scale with realized error. After metric-space decoding, $\mathcal{L}_{vel}$ matches consecutive predicted and target displacements. The soft target for $\mathcal{L}_{gate}$ is the normalized error reduction of the raw residual over using no correction; $\mathcal{L}_{sp}$ discourages gates from activating without benefit. Rigid weights apply to regression, calibration, and gate supervision, whereas $\mathcal{L}_{geom}$ is enabled only for the final variant. This division makes the objective more than an unstructured sum: accuracy, confidence, temporal consistency, selection, and within-ROI geometry each have a separate role.

The appendix gives the exact formulas, coefficients, optimizer, checkpoint rule, and four seeds (42, 7, 13, and 21), and reproduces the architecture diagram at larger scale. Selective Residual is the base objective; Rigid-Weighted Residual applies $w_{r,j,h}$; Rigid+Geometry Residual fine-tunes the weighted model with $\mathcal{L}_{geom}$. Every row therefore has identical causal inputs, normalization fitted on the training split, output decoding, parameter count, and inference cost. Visual fusion, ego conditioning, and a scaled development setting appear only in Appendix Tables 17--20 because they change the input or training protocol.

\section{Experiments}
\label{sec:experiments}

\begin{table*}[t]
\centering
\caption{Full-trainval results (meters; lower is better). Compact ADE/FDE entries are four-seed mean $\pm$ standard deviation; their Chamfer entries use the saved common evaluation pass. MTP is a single-run same-target adaptation.}
\label{tab:1}
\small
\setlength{\tabcolsep}{6pt}
\begin{tabular}{lcccc}
\toprule
Predictor & Params & ADE & FDE & Chamfer \\
\midrule
Constant Velocity (CV) & 0 & 0.2639 & 0.4219 & 0.8777 \\
Rigid-Box Velocity & 0 & 0.2741 & 0.4296 & 0.9443 \\
Rigid-Box Acceleration & 0 & 0.3789 & 0.6491 & 0.7742 \\
Selective Residual & 67,315 & $0.2091\pm0.0003$ & $0.3262\pm0.0006$ & 0.5156 \\
Rigid-Weighted Residual & 67,315 & $0.2076\pm0.0003$ & $0.3235\pm0.0006$ & 0.5188 \\
Rigid+Geometry Residual$^{\dagger}$ & 67,315 & $0.2067\pm0.0003$ & $0.3219\pm0.0005$ & 0.5206 \\
MTP Adaptation & 11.75M & 0.2417 & 0.3695 & -- \\
\midrule
\multicolumn{5}{l}{\footnotesize $\dagger$ geometry-consistency training; inference architecture and size are unchanged.}\\
\bottomrule
\end{tabular}
\end{table*}

\subsection*{Experimental Setup}

All methods in Table~\ref{tab:1} use the same validation point identities, horizons, and ADE/FDE implementation on the benchmark of Section~\ref{sec:problem}. The three learned compact rows share one 67,315-parameter architecture and differ only in training objective. We report four-seed means and standard deviations for them; deterministic kinematic baselines and the MTP adaptation have one value.

The external comparator adapts the nuScenes-devkit MTP design~\citep{phanminh2020covernet,chai2020multipath,varadarajan2022multipathpp}. A ResNet-18 agent-history raster backbone predicts six future-center modes; the scorer-selected trajectory is converted to future box poses and then applied to the current ROI-local points. This conversion makes the target and point identities identical to ours. It should be understood as an MTP-style protocol bridge, not a full reproduction of richer map-conditioned forecasting systems. Its saved comparison pack does not contain the grouped point sets needed by our Chamfer aggregator, so that cell is unreported; Appendix Tables 15--16 give accuracy and compute details.

The remaining baselines form targeted controls. Pointwise CV asks whether recent local history suffices. Rigid-box velocity tests explicit shape transport with constant box motion, and rigid-box acceleration asks whether a higher-order kinematic prior helps. The learned rows then isolate whether residual prediction, hard-case weighting, and geometry supervision improve the same inference interface. Scene flow and occupancy cannot be inserted as numerical rows without defining a conversion from future observed points or dense cells to fixed current-point identities. We treat that as future protocol work rather than silently comparing different tasks. Appendix Tables 17--20 likewise separate visual, ego-conditioned, and scaled variants because their inputs or training setting differ.

\subsection*{Proxy Validity Diagnostic}

The proxy deliberately replaces unavailable correspondence, so Table 3 tests whether it nevertheless remains geometrically related to future observations. For 80 held-out validation ROIs and 221 ROI-horizon sets, we extract visible future LiDAR inside each future annotated box and compute set distance to the proxy and predictions.

The rigid proxy is closest to observed points (0.348) but not identical to them, consistent with sampling and visibility changes. Among causal predictions, the compact model reduces mean Chamfer by 8.0\% relative to CV and moving-object Chamfer by 19.6\%, and also improves over MTP.

\begin{table}[t]
\centering
\caption{Benchmark scale. The official nuScenes scene split prevents scene, ROI, and point overlap between training and validation.}
\label{tab:2}
\footnotesize
\setlength{\tabcolsep}{2pt}
\begin{tabular}{@{}ll@{}}
\toprule
Item & Value \\
\midrule
Keyframes & 34,149 \\
ROI groups & 321,969 \\
Point samples & 6,418,429 \\
Train / validation points & 5,357,135 / 1,061,294 \\
History / future horizons & 6 / 3 keyframes \\
Prediction target & current ROI-local points \\
Main metrics & pointwise ADE/FDE, ROI Chamfer \\
\bottomrule
\end{tabular}
\end{table}

\begin{figure}[t]
  \centering
  \includegraphics[width=\columnwidth]{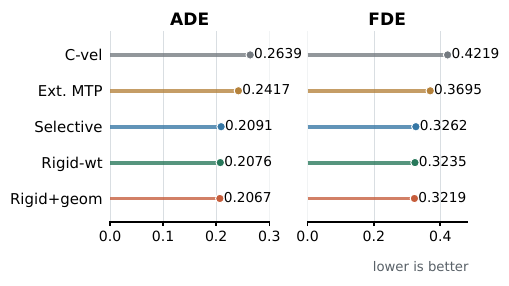}
  \caption{Model progression under one target. Error bars are standard deviations across four seeds; CV and MTP are deterministic and single-run values, respectively.}
  \label{fig:3}
\end{figure}

Because this subset is small and lacks correspondence, it supports geometric plausibility rather than serving as the primary benchmark validation.

\subsection*{Main Results}

Table~\ref{tab:1} and Figure~\ref{fig:3} establish three results. First, explicit rigid kinematics are not sufficient: rigid-box velocity trails pointwise CV, while acceleration further degrades ADE/FDE. Second, a trajectory model transfers positively but incompletely: MTP improves CV by 8.4\% ADE and 12.4\% FDE, yet the compact geometry model improves MTP by a further 14.5\% and 12.9\%. Third, all learned compact variants are stable across seeds, with standard deviations at or below 0.0006.

\begin{table}[t]
\centering
\caption{Observed-LiDAR sanity check. Chamfer is measured to visible future LiDAR inside future boxes; this is a partial-visibility diagnostic, not point-correspondence ground truth.}
\label{tab:3}
\footnotesize
\setlength{\tabcolsep}{4pt}
\begin{tabular}{lcc}
\toprule
Comparison & Mean & Moving mean \\
\midrule
Rigid proxy vs. observed & 0.348 & -- \\
CV prediction vs. observed & 0.427 & 0.846 \\
MTP prediction vs. observed & 0.414 & 0.789 \\
Compact prediction vs. observed & 0.393 & 0.680 \\
\bottomrule
\end{tabular}
\end{table}

Selective Residual lowers CV error by 0.0548 ADE and 0.0957 FDE. Rigid-aware weighting enlarges these reductions to 0.0563 (21.3\%) and 0.0984 (23.3\%), supporting the decision to emphasize long-horizon and prior-disagreement cases. Geometry training produces a smaller but consistent further reduction to $0.2067\pm0.0003 / 0.3219\pm0.0005$. Appendix Table 13 confirms corresponding improvements in centered Chamfer, pairwise-distance error, and radius error.

The ordinary Chamfer column measures nearest-neighbor set distance before centering and does not order the methods like identity-aware ADE/FDE: rigid-box acceleration, for example, has better Chamfer than the other kinematic baselines despite substantially worse displacement error. Geometry training also changes saved-pass Chamfer from 0.5188 to 0.5206 while improving its explicitly targeted centered geometry metrics. We therefore treat ADE/FDE as primary, report Chamfer as complementary, and retain Rigid-Weighted Residual as the cleanest reference for paired inference against CV.

\subsection*{Where Do Gains Occur?}

The advantage increases with horizon: relative to CV, geometry-model error falls by 15.3\% at $h_{1}$, 21.3\% at $h_2$, and 23.7\% at $h_{3}$. The same pattern appears across difficult subsets. Dynamic FDE decreases from 1.2270 to $0.8887\pm0.0014$ (27.6\%) and improves on MTP by 9.3\%; far-range FDE decreases by 23.8\%. Thus the overall result is not obtained by optimizing the abundant easy, near-static cases. It strengthens precisely as constant-motion extrapolation accumulates error.

The paired rows address dependence between points from the same object. Resampling at the ROI level gives a 0.0950 mean FDE improvement over CV with 95\% interval [0.0917, 0.0985]; on dynamic ROIs the improvement is 0.3151 [0.3014, 0.3278]. These ROI-weighted gains differ slightly from the point-weighted subtraction in Table~\ref{tab:1}, as expected from the two aggregation units, but both support the same ordering. The intervals are well separated from zero rather than relying only on small cross-seed standard deviations.

\begin{table}[t]
\centering
\caption{Hard-regime and horizon results. Slice entries are four-seed geometry-model means $\pm$ standard deviations. Paired entries are Rigid-Weighted FDE gains with 95\% ROI-bootstrap intervals.}
\label{tab:4}
\footnotesize
\setlength{\tabcolsep}{3pt}
\begin{tabular}{llc}
\toprule
View & Comparator & Compact evidence \\
\midrule
Dyn. FDE & CV 1.2270 / MTP 0.9797 & $0.8887\pm0.0014$ \\
Far FDE & CV 0.4705 & $0.3586\pm0.0008$ \\
$h_1$ ADE & CV 0.1170 / MTP 0.1232 & $0.0991\pm0.0001$ \\
$h_2$ ADE & CV 0.2527 / MTP 0.2325 & $0.1989\pm0.0003$ \\
$h_3$ ADE & CV 0.4219 / MTP 0.3695 & $0.3219\pm0.0005$ \\
Pair gain & overall vs. CV & 0.0950 [0.0917, 0.0985] \\
Pair dyn. & dynamic vs. CV & 0.3151 [0.3014, 0.3278] \\
\bottomrule
\end{tabular}
\end{table}

\begin{table}[t]
\centering
\caption{Breadth across coarse validation strata. Compact is geometry-model FDE and Gain is improvement over CV. Appendix Tables 11--12 report full deviations and MTP results.}
\label{tab:5}
\scriptsize
\setlength{\tabcolsep}{2.5pt}
\begin{tabular}{llccc}
\toprule
View & Bin & ROIs & Compact & Gain \\
\midrule
Cat. & Car & 23,207 & 0.4133 & 0.1559 \\
Cat. & Ped. & 6,653 & 0.2809 & 0.0262 \\
Cat. & Cycle & 1,104 & 0.3861 & 0.1159 \\
Cat. & Heavy veh. & 10,997 & 0.3747 & 0.0844 \\
Cat. & Other & 11,375 & 0.0998 & 0.0234 \\
Density & Sparse & 18,043 & 0.3190 & 0.0789 \\
Density & Dense & 17,733 & 0.3325 & 0.1141 \\
Speed & Near-static & 40,753 & 0.1519 & 0.0280 \\
Speed & Moderate & 5,345 & 0.5540 & 0.1553 \\
Speed & Strong & 7,238 & 1.1039 & 0.4344 \\
Slice & Low vis. & 8,873 & 0.2584 & 0.0638 \\
Slice & Far & 29,588 & 0.3556 & 0.1056 \\
\bottomrule
\end{tabular}
\end{table}

Table 5 tests a different failure mode: an aggregate gain could be driven by cars or by dense ROIs containing many points. Instead, gains remain positive for every reported coarse category and for both sparse and dense groups. Their magnitude is informative. Near-static ROIs gain 0.0280 FDE, while moderate- and strong-motion ROIs gain 0.1553 and 0.4344; pedestrian gains are smaller than car, cycle, and heavy-vehicle gains. This behavior matches a selective residual model whose anchor is already hard to beat when motion is simple.

Together, the evidence progresses from full-split accuracy (Table 1), to relation with observed future LiDAR (Table 3), to correlated-sample inference and difficult regimes (Table 4), and finally to breadth (Table 5). Appendix Tables 6--8 provide full ablations and horizon/slice results; Tables 11--14 expand stratification and geometry metrics; and Figures 14--16 show representative predictions and failure cases.

Appendix Tables 15--20 separately document MTP, visual fusion, ego conditioning, and scaled-setting studies so that these altered interfaces do not inflate the main comparison.

\section{Limitations and Intended Use}
\label{sec:limitations}

This work measures motion under annotated rigid box poses, not all future 3D geometry. Its principal limitation is therefore the target itself: annotation errors transfer directly to supervision, and one transform cannot represent articulation, deformation, visibility changes, or newly exposed surfaces. The observed-LiDAR experiment probes this gap on 80 ROIs, but its size and lack of point correspondence make it a sanity check, not proof that the proxy equals the future surface.

Second, annotation tracks define both ROI identity and the causal history. The main models do not receive future object state, but evaluation assumes a tracked query and accurate current/past poses. We have not established performance under detector or tracker noise, nor tracker-free deployment. Third, evidence is limited to nuScenes trainval at three horizons through 1.5 seconds. Longer-term motion, other sensors and cities, macro-scene uncertainty, and transfer across datasets remain open. Temporally adjacent ROIs within a scene may also be correlated beyond the ROI unit used in our bootstrap; scene-block inference would be a useful additional check.

Finally, the study evaluates proxy accuracy rather than downstream collision avoidance or planning benefit. It includes one adapted trajectory comparator, not exhaustive scene-flow, occupancy, or forecasting reproductions. Such methods become directly comparable only after causal inputs and outputs are mapped to the same fixed current-point identities. The benchmark is intended as a focused evaluation layer and compact reference for that comparison, not as evidence of dense-world reconstruction or system-level superiority.

\section{Conclusion}
\label{sec:conclusion}

We introduced ROI-query local sparse 3D forecasting as an identity-preserving bridge between agent trajectories and dense future-scene prediction. A rigid annotation proxy makes the task measurable on the complete nuScenes trainval split, and an explicit causal/oracle separation makes its assumptions auditable. Within this protocol, a 67,315-parameter residual-over-CV model reduces ADE/FDE by 21.3\%/23.3\%; geometry training improves them further to $0.2067\pm0.0003 / 0.3219\pm0.0005$. Positive ROI-bootstrap intervals, larger dynamic and long-horizon gains, broad strata, and an observed-LiDAR diagnostic support the result from complementary views. The resulting benchmark and reference establish a concrete basis for stronger ROI, trajectory, scene-flow, and occupancy adaptations under a shared target, while the rigid-proxy and tracked-query limitations remain explicit. For future comparisons, the important requirement is not only a lower score but a clear mapping from each method's native output to the retained current-point identities and the same causal input set.

{
\small
\bibliographystyle{ieeenat_fullname}
\bibliography{main}
}

\clearpage
\appendix
\onecolumn
\setcounter{equation}{0}          
\renewcommand{\theequation}{\arabic{equation}}

\begin{center}
{\Large\bf Appendix}\par
\vspace{6pt}
\end{center}

\section{Benchmark Construction Details}
\label{sec:supp_benchmark}

This appendix extends the main paper without widening its claim boundary. Section~\ref{sec:supp_benchmark} fixes the benchmark construction and the subset definitions reused throughout the later analyses. Section~\ref{sec:supp_extended} then revisits the public compact line at a finer level of resolution, including paired support, horizon-wise and slice-wise analysis, stratified evidence, and geometry-coherence diagnostics. Section~\ref{sec:supp_followups} stays on the same protocol while examining neighboring directions, including the external MTP comparison, the frozen DINOv2 visual follow-up, and the appendix-only ego-conditioning check. Section~\ref{sec:supp_scaled} records the scaled auxiliary development line, Section~\ref{sec:supp_implementation} explains the architectural and training continuity behind these results, Section~\ref{sec:supp_qualitative} interprets representative successes and failures, and Section~\ref{sec:supp_repro} closes with reproducibility and scope notes. Read from beginning to end, the appendix is meant to sharpen the evidence already visible in the main text rather than to introduce a second, differently scoped paper.

The public benchmark is built around tracked ROI groups on a completed nuScenes-derived protocol~\citep{caesar2020nuscenes} rather than around future scene reconstruction. A tracked 3D annotation box defines the queried region, the real current-frame LIDAR\_TOP returns inside that box define the observed sparse local geometry, and future targets are obtained by rigidly propagating the current ROI-local point set through the tracked future poses of the same instance. This construction matters because it gives the task a geometric proxy target while keeping that target local, explicit, and reproducible. It also fixes the claim boundary early. The benchmark is an annotation-track rigid-proxy protocol: it does not supervise dense future geometry, scene occupancy, future visibility, or a full world model, and it should not be read as a tracker-free deployment benchmark.

The released full-trainval protocol uses $M = 6$ history keyframes, including the current keyframe, and $K = 3$ future horizons. At the nuScenes 2 Hz keyframe rate, this is a five-step history ending at the query frame and targets at approximately 0.5, 1.0, and 1.5 seconds. The benchmark filters ROIs so that the current box contains enough LiDAR support to define a meaningful local point set, retains a bounded number of ROI-local points per queried instance, and then reuses that fixed local geometry across the short future horizon through tracked rigid motion. On the completed benchmark, this procedure covers all 34,149 expected keyframe LIDAR\_TOP files, yields 6,418,429 point-level samples, and groups them into 321,969 ROI groups, with 5,357,135 training samples and 1,061,294 validation samples and no missing current-frame LiDAR files. The split follows the official nuScenes train/validation scene partition, so validation scenes and ROI groups are not shared with training. The reported aggregate ADE/FDE metrics remain point-weighted, however, and temporally adjacent ROI groups within the same scene are correlated; this is why paired ROI-group support is reported for selected comparisons and why macro-scene or block-bootstrap reporting remains a useful future extension. Those scale statistics are worth restating here because they make clear that the appendix is not analyzing a pilot split or a curated subset. It is analyzing the same completed public protocol that anchors the main paper.

The causal boundary of each tensor is fixed as follows. Current ROI-local points and box size come from the current keyframe; the past local trajectory is created by transporting that same current local point set through current and past annotation poses, not by matching raw LiDAR returns across time; current box velocity and the rigid-box-motion prior are defined from current and earlier annotation poses with backward finite differences; and future annotation poses are used only to construct supervision and evaluation targets. Optional future ego-motion deltas are treated as a planner-style side signal and are confined to explicitly labeled appendix ablations. This audit is important because the benchmark deliberately uses oracle annotations to define the proxy, while the no-ego compact model interface does not consume future object states or future LiDAR.

These protocol details also explain how the later appendix sections should be read. The appendix-only analyses reuse the same queried ROI construction, the same rigid local-geometry target, and the same validation split as the main public table. What changes is not the benchmark itself, but the level of resolution at which the evidence is inspected. Horizon-wise, slice-wise, category-wise, and geometry-coherence analyses are therefore directly comparable because they all remain inside the same ROI-query local sparse future 3D evaluation layer.

The subset rules used later in the appendix are deliberately simple for the same reason. The dynamic subset uses current box speed greater than 0.5 m/s, the low-visibility subset uses nuScenes visibility level at most 2, and the far subset uses a median split on current xy distance in the validation split. The later category, density, and speed tables likewise reuse metadata already present in the benchmark rather than introducing a second annotation scheme. This is worth stating explicitly because the appendix is strongest when it reads as a deeper pass over one stable benchmark rather than as a collection of loosely related side evaluations. With that boundary fixed, the next section returns to the public results and asks how far the compact gain survives closer inspection.

\section{Extended Public-Benchmark Results}
\label{sec:supp_extended}

\suppfigure[0.62\textwidth]{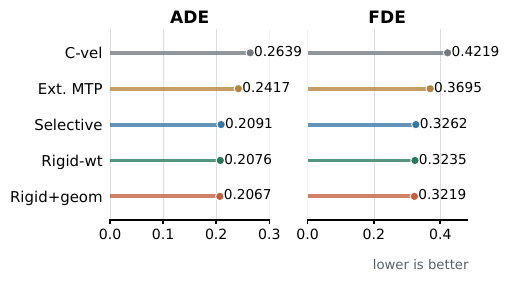}{Public compact progression on the completed benchmark. The progression remains small in absolute scale, but the ordering is now clean and stable: selective first, rigid-weighted next, and the four-seed geometry-consistency follow-up last.}{fig:4}

With the benchmark boundary fixed in Section~\ref{sec:problem}, this section returns to the main public result at the level of evidence that would have distracted from the main paper. The question is no longer only whether the compact residual-over-CV family beats the lightweight motion baselines on the completed full-trainval benchmark. The more useful appendix question is why that result remains credible once it is checked across seeds, sliced more finely, stratified across coarse ROI groups, and examined through geometry-centered diagnostics that ordinary pointwise metrics only expose indirectly.

The progression table below, together with Figure 4, summarizes the first part of that argument.

\suppfigure[0.62\textwidth]{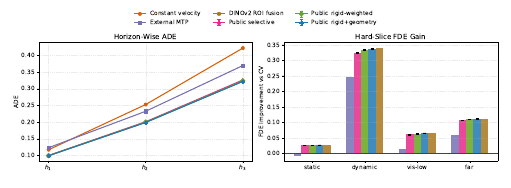}{Horizon and hard-slice behavior on the public benchmark. The gap between compact learned models and the kinematic baseline is modest on easy slices and substantially clearer on long-horizon and dynamic views.}{fig:5}

The most important update is that the geometry-consistency follow-up can now be described as the four-seed public best inside the compact residual-over-CV family. The refreshed four-seed progression shows a consistent sequence: the base selective model reaches $0.2091\pm0.0003/0.3262\pm0.0006$, rigid-aware weighting tightens that to $0.2076\pm0.0003/0.3235\pm0.0006$, and the ROI-group geometry follow-up reaches $0.2067\pm0.0003/0.3219\pm0.0005$. This changes the tone of the public story in a small but important way. The conclusion is no longer resting on a visually appealing but weakly supported one-seed refinement. The appendix can now describe the compact progression as a seed-checked sequence.

The next pair of tables, together with Figure 5, asks where that gain appears.

\begin{supptable}{Compact public ablation on the completed full-trainval benchmark. The geometry row is the four-seed follow-up, and its deltas are measured against the matching-seed rigid-weighted reference.}{tab:6}
\small
\setlength{\tabcolsep}{5pt}
\begin{tabular}{lccccc}
\toprule
Variant & Seeds & ADE & FDE & $\Delta$ADE & $\Delta$FDE \\
\midrule
Base selective & 4 & $0.2091\pm0.0003$ & $0.3262\pm0.0006$ & -- & -- \\
+ rigid weighting & 4 & $0.2076\pm0.0003$ & $0.3235\pm0.0006$ & $-0.0014$ & $-0.0027$ \\
+ ROI-group geom.$^{\dagger}$ & 4 & $0.2067\pm0.0003$ & $0.3219\pm0.0005$ & $-0.0010$ & $-0.0016$ \\
\midrule
\multicolumn{6}{l}{\footnotesize $\dagger$ current four-seed public best inside the compact residual-over-CV family.}\\
\bottomrule
\end{tabular}
\end{supptable}

\begin{supptable}{Public-benchmark horizon analysis. Multi-seed compact rows report mean $\pm$ std.}{tab:7}
\small
\setlength{\tabcolsep}{5pt}
\begin{tabular}{lccc}
\toprule
Model & $h_1$ ADE & $h_2$ ADE & $h_3$ ADE \\
\midrule
Constant velocity & 0.1170 & 0.2527 & 0.4219 \\
External MTP & 0.1232 & 0.2325 & 0.3695 \\
Public selective & $0.0999\pm0.0001$ & $0.2011\pm0.0003$ & $0.3262\pm0.0006$ \\
Public rigid-weighted & $0.0995\pm0.0001$ & $0.1999\pm0.0003$ & $0.3235\pm0.0006$ \\
Public rigid+geometry & $0.0991\pm0.0001$ & $0.1989\pm0.0003$ & $0.3219\pm0.0005$ \\
DINOv2 ROI fusion & 0.0994 & 0.1994 & 0.3224 \\
\bottomrule
\end{tabular}
\end{supptable}

Read horizon by horizon and on the harder slices, the progression becomes more informative. The gain does not arise from easy static cases alone. The best compact public model reaches $h_3$ ADE $0.3219\pm0.0005$ against 0.4219 for constant velocity, dynamic-subset FDE $0.8887\pm0.0014$ against 1.2270, and far-range FDE $0.3586\pm0.0008$ against 0.4705. In other words, the learned correction matters most where rigid transport begins to drift away from the short-horizon local geometry target. That pattern is exactly what one would hope to see from a compact residual-over-CV predictor, and it is more revealing than another restatement of the overall mean alone.

The observed-LiDAR diagnostic that was compressed in the main paper is reproduced in Table 9. For each future horizon in a held-out validation subset, visible future LiDAR points are extracted inside the future annotated box and compared with the rigid-proxy target and model predictions using Chamfer distance. This remains only a partial-visibility sanity check: future LiDAR sees the visible surfaces at that time, while the benchmark proxy carries the current ROI-local point set forward.

The rigid proxy has 0.257 median and 0.621 p90 Chamfer on this subset. The diagnostic is too small to validate the benchmark by itself, but it is useful as a boundary check: compact predictions are closer to observed future LiDAR than CV and MTP in mean Chamfer, while the proxy remains explicitly distinct from true future point geometry.

For convenience, Table 10 collects the compact diagnostic summary that is no longer shown in the main paper. The table is intentionally placed here because it combines several supporting views: observed-LiDAR sanity checks, hard slices, late-horizon behavior, and ROI-group bootstrap intervals. These details are useful for auditing the main result, but they are not needed before a reader has understood the task, method, and primary benchmark table.

Figure 6 makes the same point from the benchmark side rather than the model-comparison side. The validation split is not dominated by one homogeneous easy regime. High-speed and far-range ROI groups appear often enough to matter at paper scale, and the constant-velocity transport error broadens sharply once those regimes are isolated. The low-visibility slice is informative for a different reason. Its median transport error is not as extreme as the dynamic slice, but it remains visibly above the easy-static regime even when the motion itself is not dramatic. That is why the appendix keeps the hard slices separated instead of collapsing them into one vague notion of difficulty.

\begin{supptable}{Public-benchmark hard-slice analysis. The rightmost column shows FDE improvement over constant velocity.}{tab:8}
\small
\setlength{\tabcolsep}{4pt}
\begin{tabular}{lccccc}
\toprule
Model & static FDE & dynamic FDE & vis-low FDE & far FDE & $\Delta$FDE vs CV \\
\midrule
Constant velocity & 0.1772 & 1.2270 & 0.3197 & 0.4705 & 0.0000 \\
External MTP & 0.1841 & 0.9797 & 0.3058 & 0.4115 & 0.0524 \\
Public selective & $0.1509\pm0.0002$ & $0.9032\pm0.0020$ & $0.2580\pm0.0015$ & $0.3634\pm0.0007$ & $0.0957\pm0.0006$ \\
Public rigid-weighted & $0.1508\pm0.0003$ & $0.8919\pm0.0016$ & $0.2560\pm0.0013$ & $0.3604\pm0.0008$ & $0.0984\pm0.0006$ \\
Public rigid+geometry & $0.1497\pm0.0003$ & $0.8887\pm0.0014$ & $0.2542\pm0.0011$ & $0.3586\pm0.0008$ & $0.1000\pm0.0005$ \\
DINOv2 ROI fusion & 0.1507 & 0.8873 & 0.2543 & 0.3589 & 0.0995 \\
\bottomrule
\end{tabular}
\end{supptable}

\suppfigure[\textwidth]{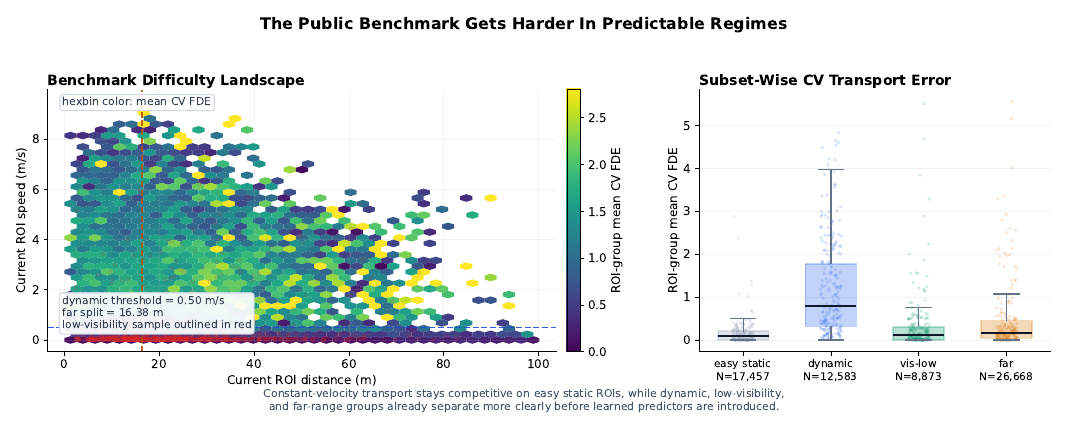}{Benchmark difficulty landscape on the completed public validation split. Dynamic, low-visibility, and far-range ROI groups are all substantial enough to matter, and naive constant-velocity transport already degrades in visibly different ways across those regimes before any learned predictor is overlaid.}{fig:6}

\begin{supptable}{Observed-LiDAR diagnostic on 80 held-out validation ROI groups and 221 ROI-horizon sets. Chamfer is measured to visible future LiDAR inside future boxes.}{tab:9}
\small
\setlength{\tabcolsep}{6pt}
\begin{tabular}{lcc}
\toprule
Comparison & Mean & Moving mean \\
\midrule
Rigid proxy vs. observed & 0.348 & -- \\
CV prediction vs. observed & 0.427 & 0.846 \\
MTP prediction vs. observed & 0.414 & 0.789 \\
Compact prediction vs. observed & 0.393 & 0.680 \\
\bottomrule
\end{tabular}
\end{supptable}

The category and density views then test whether the same conclusion survives coarse stratification. The two tables below, along with Figure 7, summarize that evidence.

The stratified evidence extends the same point from another angle. The compact public gain is not concentrated in one dominant easy category or in one unusually dense ROI regime. The geometry follow-up remains ahead of constant velocity across all reported coarse category groups, including car, pedestrian, cycle, heavy vehicle, and other. The density and speed tables further show that the benefit is still present for sparse ROIs and grows in the more difficult motion bins, with the strongest geometry FDE gain over constant velocity appearing in the stronger-motion regime. That breadth should not be overstated into a universal category claim, especially because some slices are smaller than others, but it is strong enough to show that the public result is not being carried by one convenient corner of the benchmark.

The final quantitative block in this section is the geometry-coherence table below. It addresses the method-aligned appendix question left implicit in the main text.

The geometry follow-up was introduced to improve within-ROI local shape consistency, so it should help on metrics that are less sensitive to centroid placement alone. That is exactly what the table shows. Overall centered Chamfer moves from $0.0124\pm0.0000$ to $0.0123\pm0.0001$, dynamic centered Chamfer improves in all four seeds, and the seed-42 paired ROI-group analysis is positive not only for centered Chamfer but also for pairwise-distance and radius-to-centroid errors. These shifts are not dramatic in absolute size, which is why the main paper does not oversell them, but they align closely with the training signal that differentiates the geometry follow-up from the rigid-weighted reference. Figure 15 in Section~\ref{sec:supp_qualitative} makes the same point visually.

The compact progression should be read as an incremental training-design result rather than as evidence for a qualitatively new architecture. Selective Residual establishes that a small residual-over-CV model can beat the kinematic anchor. Rigid-aware weighting then gives the clearest training-design gain by emphasizing horizons and samples where the pointwise and rigid priors disagree. The geometry follow-up adds a smaller but seed-stable endpoint: its mean FDE gain over the matching-seed rigid-weighted reference is 0.0016, and its centered-shape diagnostics move in the expected direction. This is why the main paper treats the geometry row as a compact endpoint and coherence check, not as a new model family.

The external MTP line should also be read narrowly. It is useful because it imports a familiar trajectory-forecasting family into the same ROI-local target protocol and improves over constant velocity, especially on dynamic slices. It is not meant to close the question of external baselines. Direct box-pose forecasting, noisy-track input, stronger yaw-rate models, native scene-flow adaptation, and macro-scene reporting are all natural next benchmark layers. The important result is that the proposed protocol can host such comparisons while keeping the target definition fixed.

The same benchmark can absorb stronger future baselines without changing its semantics. A direct box-pose forecaster could predict future boxes and transport current local points through them; a scene-flow or occupancy method could be compared after defining a conversion back to the same current-point identities. These extensions are why the task definition is kept explicit. They also explain why the appendix carries the longer robustness, hard-slice, and stratified analyses rather than asking the main paper to spend its first-read space on every diagnostic view.

Taken together, these analyses sharpen the public conclusion without changing its scope. The compact residual-over-CV family remains the strongest answer to the bounded local sparse future 3D task, and within that family the four-seed geometry-consistency refinement is now the clearest endpoint. The gains are not evenly large everywhere, nor should they be. They are most convincing where the benchmark is hardest and where local shape preservation matters most. Once the public story is this clear, the natural next step is to ask what happens when neighboring directions are tested on exactly the same protocol.

\section{Same-Benchmark Follow-Ups}
\label{sec:supp_followups}

\suppfigure[0.62\textwidth]{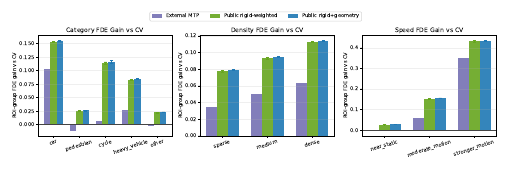}{Category, density, and motion-regime evidence for the public compact family. The appendix stratification confirms that the gains are broad, while also showing that the most visible margins appear on denser and more motion-heavy ROIs.}{fig:7}

That question motivates this section. Having established the four-seed public compact story in Section~\ref{sec:experiments}, we now stay on exactly the same benchmark and examine neighboring directions that are informative enough for the appendix but not central enough to displace the main paper's claim. The external MTP adaptation asks what a credible imported motion baseline in the MultiPath family~\citep{chai2020multipath,varadarajan2022multipathpp} looks like on this ROI-local protocol. The frozen DINOv2 cache-fusion branch asks what changes when real visual context from DINOv2~\citep{oquab2023dinov2} is added without moving the benchmark boundary. A final ego-conditioning ablation then asks whether explicit future ego motion remains a useful side signal once the compact residual-over-CV family is already in place.

Before those neighboring models are compared directly, it helps to keep the shared benchmark regimes in view. Figure 8 places four representative validation ROI groups side by side under the same protocol: one easy static case, one strong dynamic case, one far-range case, and one low-visibility case. Read against Section~\ref{sec:experiments}, the figure clarifies what these follow-ups are actually testing. They are not changing the task. They are asking whether different modeling choices help on the same bounded ROI-local regimes where naive rigid transport is already more or less stressed.

\begin{supptable}{Supporting diagnostic summary moved from the main paper. Observed-LiDAR rows are partial-visibility sanity checks, hard-slice rows report FDE, and paired rows report ROI-group bootstrap FDE improvements for Rigid-Weighted Residual.}{tab:10}
\small
\setlength{\tabcolsep}{5pt}
\begin{tabular}{lccc}
\toprule
Diagnostic view & Baseline / proxy & MTP / comparator & Compact evidence \\
\midrule
Observed-LiDAR mean Chamfer & CV 0.427 & MTP 0.414 & 0.393 \\
Observed-LiDAR moving mean Chamfer & CV 0.846 & MTP 0.789 & 0.680 \\
Rigid proxy vs. observed LiDAR & mean 0.348 & median 0.257 & p90 0.621 \\
Dynamic-slice FDE & CV 1.2270 & MTP 0.9797 & $0.8887\pm0.0014$ \\
Far-range FDE & CV 0.4705 & -- & $0.3586\pm0.0008$ \\
Horizon-3 FDE & CV 0.4219 & -- & $0.3219\pm0.0005$ \\
Paired FDE gain vs. CV & -- & overall & 0.0950 [0.0917, 0.0985] \\
Paired dynamic FDE gain vs. CV & -- & dynamic & 0.3151 [0.3014, 0.3278] \\
\bottomrule
\end{tabular}
\end{supptable}

\begin{supptable}{Category-stratified ROI-group results on the public benchmark. Compact public rows use four-seed mean $\pm$ std.}{tab:11}
\footnotesize
\setlength{\tabcolsep}{3pt}
\begin{tabular}{lcccccc}
\toprule
Category & ROI groups & CV FDE & External MTP FDE & Rigid-weighted FDE & Rigid+geometry FDE & $\Delta$FDE vs CV \\
\midrule
car & 23207 & 0.5692 & 0.4666 & $0.4153\pm0.0009$ & $0.4133\pm0.0008$ & $0.1559\pm0.0008$ \\
pedestrian & 6653 & 0.3071 & 0.3196 & $0.2818\pm0.0006$ & $0.2809\pm0.0007$ & $0.0262\pm0.0007$ \\
cycle & 1104 & 0.5020 & 0.4954 & $0.3882\pm0.0025$ & $0.3861\pm0.0029$ & $0.1159\pm0.0029$ \\
heavy vehicle & 10997 & 0.4591 & 0.4313 & $0.3765\pm0.0007$ & $0.3747\pm0.0008$ & $0.0844\pm0.0008$ \\
other & 11375 & 0.1232 & 0.1233 & $0.1008\pm0.0005$ & $0.0998\pm0.0003$ & $0.0234\pm0.0003$ \\
\bottomrule
\end{tabular}
\end{supptable}

The first follow-up block is the external MTP comparison, summarized by the two tables below and illustrated in Figure 9. The adaptation is evaluated as a single selected trajectory from its trained mode scorer; no oracle best-of-six selection is used for ADE/FDE. It predicts future centers with the MultiPath-style classification/regression objective, copies the current ROI box size, recovers yaw from the selected center displacement with a current-yaw fallback for nearly stationary predictions, and then rigidly propagates the current local point set through those recovered boxes. This makes it a trajectory-to-local-geometry comparator under the same target protocol, not a privileged access path to future annotations. Its main-table Chamfer value is omitted because the saved comparison artifact did not retain the full per-ROI point-set outputs required by the Chamfer aggregator.

The external MTP line is valuable precisely because it is neither trivial nor overclaimed. On the completed benchmark it reaches 0.2417/0.3695, improving over constant velocity by 0.0524 FDE overall and by a much larger margin on some harder motion-heavy cases. That makes it a real same-protocol comparator rather than a straw baseline. At the same time, the tables show that it still trails the compact public models by a wide margin, with an overall FDE gap of about 0.0460 to the four-seed rigid-weighted compact reference and 0.0476 to the four-seed geometry follow-up. The compute table makes the comparison more interesting rather than less: the imported external model uses roughly 11.7M trainable parameters, far above the compact public family, yet still remains well behind it on the same bounded task. Figure 9 helps explain that ranking qualitatively. The external baseline can improve over pure constant-velocity transport once motion becomes harder, but it still does not preserve ROI-local geometry as consistently as the strongest compact internal models.

The next follow-up is the frozen DINOv2 branch, summarized by the next two tables and Figure 10.

The DINOv2 ViT-L cache-fusion result is the strongest current same-benchmark visual-context follow-up, and the appendix now has a cleaner basis for describing it. Across four seeds, the frozen cache-fusion branch reaches $0.2072\pm0.0003/0.3227\pm0.0005$, beats the rigid-weighted compact reference on FDE in all four seeds, and improves that reference by $0.0008\pm0.0003$ on mean FDE. That is enough to rule out the interpretation that the original visual result was only a lucky single seed. At the same time, the same aggregate comparison also explains why the DINO branch remains a follow-up rather than a method replacement. The geometry-consistency model still reaches $0.2067\pm0.0003/0.3219\pm0.0005$, and the DINO branch does not beat it on FDE in any of the four executed seeds. Figure 10 and the compute table make the second point hard to ignore. The visual branch introduces a 304M-parameter frozen backbone and a nontrivial cache build plus prediction cost, while the gain over the compact geometry model remains absent. The appendix can therefore describe DINOv2 as meaningful same-benchmark visual-context evidence without letting it displace the compact public story.

The final same-benchmark block addresses that last question directly. The table below and Figure 11 show that explicit future ego-motion conditioning is not neutral on this benchmark.

\begin{supptable}{Density / speed / visibility-range ROI-group results. Compact public rows use four-seed mean $\pm$ std.}{tab:12}
\scriptsize
\setlength{\tabcolsep}{1pt}
\begin{tabular}{@{}llcccccc@{}}
\toprule
\shortstack{Strati-\\fication} & Bin & \shortstack{ROI\\groups} & \shortstack{External\\MTP FDE} & \shortstack{Rigid-weighted\\FDE} & \shortstack{Rigid+geometry\\FDE} & \shortstack{External $\Delta$\\vs CV} & \shortstack{Geometry $\Delta$\\vs CV} \\
\midrule
density & sparse & 18043 & 0.3639 & $0.3205\pm0.0007$ & $0.3190\pm0.0006$ & 0.0341 & $0.0789\pm0.0006$ \\
density & medium & 17560 & 0.3577 & $0.3144\pm0.0008$ & $0.3127\pm0.0007$ & 0.0499 & $0.0949\pm0.0007$ \\
density & dense & 17733 & 0.3835 & $0.3341\pm0.0004$ & $0.3325\pm0.0004$ & 0.0631 & $0.1141\pm0.0004$ \\
speed & near-static & 40753 & 0.1855 & $0.1531\pm0.0004$ & $0.1519\pm0.0003$ & $-0.0056$ & $0.0280\pm0.0003$ \\
speed & moderate motion & 5345 & 0.6500 & $0.5566\pm0.0014$ & $0.5540\pm0.0010$ & 0.0593 & $0.1553\pm0.0010$ \\
speed & stronger motion & 7238 & 1.1902 & $1.1073\pm0.0031$ & $1.1039\pm0.0028$ & 0.3481 & $0.4344\pm0.0028$ \\
visibility/range & visibility low & 8873 & 0.3076 & $0.2602\pm0.0012$ & $0.2584\pm0.0011$ & 0.0147 & $0.0638\pm0.0011$ \\
visibility/range & visibility high & 44463 & 0.3805 & $0.3355\pm0.0005$ & $0.3340\pm0.0004$ & 0.0557 & $0.1023\pm0.0004$ \\
visibility/range & near & 23748 & 0.3213 & $0.2803\pm0.0004$ & $0.2789\pm0.0003$ & 0.0414 & $0.0838\pm0.0003$ \\
visibility/range & far & 29588 & 0.4062 & $0.3573\pm0.0008$ & $0.3556\pm0.0007$ & 0.0549 & $0.1056\pm0.0007$ \\
\bottomrule
\end{tabular}
\end{supptable}

\begin{supptable}{Geometry-coherence metrics for the four-seed rigid-weighted public reference and the rigid+geometry follow-up. Values are four-seed mean $\pm$ std; lower is better.}{tab:13}
\small
\setlength{\tabcolsep}{4pt}
\begin{tabular}{llcccc}
\toprule
Model & Scope & Centered Chamfer & Centroid Err. & Pairwise Err. & Radius Err. \\
\midrule
Public rigid-weighted & overall & $0.0124\pm0.0000$ & $0.2068\pm0.0003$ & $0.0051\pm0.0000$ & $0.0037\pm0.0000$ \\
Public rigid-weighted & dynamic & $0.0331\pm0.0001$ & $0.5429\pm0.0008$ & $0.0130\pm0.0001$ & $0.0095\pm0.0001$ \\
Public rigid-weighted & vis-low & $0.0097\pm0.0001$ & $0.1707\pm0.0007$ & $0.0039\pm0.0000$ & $0.0028\pm0.0000$ \\
Public rigid-weighted & far & $0.0137\pm0.0001$ & $0.2339\pm0.0005$ & $0.0055\pm0.0001$ & $0.0040\pm0.0000$ \\
Public rigid-weighted & $h_3$ & $0.0189\pm0.0001$ & $0.3214\pm0.0006$ & $0.0083\pm0.0001$ & $0.0061\pm0.0001$ \\
Public rigid+geometry & overall & $0.0123\pm0.0001$ & $0.2058\pm0.0003$ & $0.0050\pm0.0001$ & $0.0037\pm0.0000$ \\
Public rigid+geometry & dynamic & $0.0329\pm0.0002$ & $0.5411\pm0.0008$ & $0.0129\pm0.0002$ & $0.0095\pm0.0001$ \\
Public rigid+geometry & vis-low & $0.0096\pm0.0001$ & $0.1696\pm0.0006$ & $0.0038\pm0.0000$ & $0.0027\pm0.0000$ \\
Public rigid+geometry & far & $0.0135\pm0.0001$ & $0.2328\pm0.0004$ & $0.0054\pm0.0001$ & $0.0040\pm0.0000$ \\
Public rigid+geometry & $h_3$ & $0.0187\pm0.0001$ & $0.3198\pm0.0005$ & $0.0081\pm0.0001$ & $0.0059\pm0.0001$ \\
\bottomrule
\end{tabular}
\end{supptable}

Across four seeds, the selective + ego branch reaches $0.2052\pm0.0005 / 0.3190\pm0.0010$, improving on the non-ego selective reference by $0.0073\pm0.0014$ FDE on average and winning on FDE in all four seeds. The effect is even cleaner on the rigid-weighted line. The rigid-weighted + ego branch reaches $0.2032\pm0.0003 / 0.3154\pm0.0006$, improves on the non-ego rigid-weighted reference by $0.0081\pm0.0011$ FDE on average, wins on FDE in all four seeds, and also moves ahead of the geometry-consistency follow-up on aggregate ADE/FDE. The dynamic and far-range columns improve in the same direction, which suggests that explicit ego deltas remove a small but systematic source of frame-motion ambiguity even in this deliberately local short-horizon setting.

At the same time, this result belongs in the appendix precisely because it changes the conditioning interface rather than only sharpening the original compact geometry line. The geometry-consistency follow-up remains the strongest refinement inside the original no-extra-future-conditioning compact family. The ego branch, by contrast, exposes an additional future ego-motion signal to the predictor and therefore answers a slightly different same-benchmark question. The honest reading is therefore two-layered. If the paper asks what the compact public family can do without extra future ego conditioning, the geometry model remains the clean end-point. If the appendix asks whether explicit ego deltas are a useful side signal under the same evaluation protocol, the answer is yes, and the rigid-weighted + ego branch is currently the strongest completed appendix-only ablation. Read in that narrower way, the ranking among same-benchmark neighbors is now clearer: the rigid-weighted + ego branch is the strongest current appendix-only ablation, the DINO cache branch remains the strongest visual-context follow-up, and the external MTP adaptation remains a credible but clearly weaker same-protocol comparator. Having exhausted those same-benchmark neighbors, the appendix can step outside the public protocol once, only to document the auxiliary scaled line that shaped this family earlier in development.

\section{Scaled-Setting Auxiliary Development Line}
\label{sec:supp_scaled}

After staying within the public protocol throughout Section~\ref{sec:experiments}, it is useful to step outside it once, but only in a controlled way. The scaled line should still be read as an auxiliary development trace rather than as a second paper-facing benchmark. Its value is that it shows the same compact residual-over-CV family improving step by step under a stable internal local sparse future 3D setting. That matters for interpretation because it makes the public benchmark result look less like an isolated public-data tuning exercise and more like the public endpoint of a longer compact-model development line.

\begin{supptable}{Seed-42 paired ROI-group improvements for geometry-centered metrics. Positive improvement means the rigid+geometry follow-up is better than the rigid-weighted reference.}{tab:14}
\small
\setlength{\tabcolsep}{5pt}
\begin{tabular}{llcccc}
\toprule
Scope & Metric & Rigid-weighted & Rigid+geometry & Improve. & 95\% CI \\
\midrule
overall & centered chamfer & 0.0124 & 0.0122 & 0.0003 & [0.0002, 0.0003] \\
overall & pairwise distance error & 0.0051 & 0.0049 & 0.0002 & [0.0002, 0.0002] \\
overall & radius error & 0.0037 & 0.0036 & 0.0001 & [0.0001, 0.0001] \\
dynamic & centered chamfer & 0.0330 & 0.0326 & 0.0004 & [0.0003, 0.0004] \\
dynamic & pairwise distance error & 0.0129 & 0.0126 & 0.0003 & [0.0003, 0.0003] \\
dynamic & radius error & 0.0095 & 0.0092 & 0.0002 & [0.0002, 0.0003] \\
$h_3$ & centered chamfer & 0.0190 & 0.0186 & 0.0004 & [0.0004, 0.0004] \\
$h_3$ & pairwise distance error & 0.0083 & 0.0080 & 0.0003 & [0.0002, 0.0003] \\
$h_3$ & radius error & 0.0060 & 0.0058 & 0.0002 & [0.0002, 0.0002] \\
\bottomrule
\end{tabular}
\end{supptable}

\begin{supptable}{Appendix slice analysis for the same-benchmark external MTP adaptation. Compact rows use four-seed mean $\pm$ std where available; lower is better.}{tab:15}
\scriptsize
\setlength{\tabcolsep}{1.6pt}
\begin{tabular}{@{}lccccccc@{}}
\toprule
Model & Overall ADE & Overall FDE & Dynamic FDE & Vis-low FDE & Far FDE & $h_3$ ADE & $\Delta$FDE vs CV \\
\midrule
Constant velocity & 0.2639 & 0.4219 & 1.2270 & 0.3197 & 0.4705 & 0.4219 & 0.0000 \\
External MTP & 0.2417 & 0.3695 & 0.9797 & 0.3058 & 0.4115 & 0.3695 & 0.0524 \\
Public rigid-weighted & $0.2076\pm0.0003$ & $0.3235\pm0.0006$ & $0.8919\pm0.0016$ & $0.2560\pm0.0013$ & $0.3604\pm0.0008$ & $0.3235\pm0.0006$ & $0.0984\pm0.0006$ \\
Public rigid+geometry & $0.2067\pm0.0003$ & $0.3219\pm0.0005$ & $0.8887\pm0.0014$ & $0.2542\pm0.0011$ & $0.3586\pm0.0008$ & $0.3219\pm0.0005$ & $0.1000\pm0.0005$ \\
\bottomrule
\end{tabular}
\end{supptable}

The robustness table below and Figure 12 summarize the new closing update for that line.

The scaled line had previously stopped at a careful distinction between the robustness-supported phase-18 model and a later one-seed phase-19 horizon-aware candidate. The new robustness layer resolves that uncertainty. Across the same four seeds $\{42, 7, 13, 21\}$, phase 19 reaches $0.0243\pm0.0001$ ADE and $0.0283\pm0.0001$ FDE. The corresponding phase-18 robust baseline is $0.0250\pm0.0001$ and $0.0292\pm0.0002$, while the phase-17 robust predecessor is $0.0258\pm0.0001$ and $0.0302\pm0.0003$. The dynamic and long-horizon columns move in the same direction, which is exactly what one would expect from a horizon-aware temporal-target refinement rather than from a cosmetic metric fluctuation.

The more interesting part of the new scaled evidence is not only the lower aggregate error, but the way that the auxiliary diagnostics continue to align with the intended mechanism. The phase-19 robustness report records a passing decision, recommends archive promotion, and shows seed-matched teacher-gap improvement and target-focus improvement in all four seeds. The teacher gap drops from 0.0061 to 0.0054, while target focus rises from 0.3670 to 0.4061. In other words, the new robust result is not merely numerically better than phase 18. It also looks more like a model that is converting a larger share of the teacher-guided temporal signal into the deployed compact predictor. That is the kind of auxiliary evidence that belongs in the appendix, because it strengthens the family-development story without requiring the paper to merge dissimilar benchmarks.

This remains the key interpretive boundary for the scaled line. The scaled values are not directly comparable to the public benchmark values, because the data source, difficulty, and benchmark semantics differ. What transfers across the two lines is the qualitative lesson. Blind backbone scaling is still not the main answer, whereas compact structure and better training objectives continue to matter. Read in that way, the scaled appendix supports the public benchmark rather than competing with it. The next section makes that continuity explicit at the level of architecture and training design.

\section{Implementation and Training Details}
\label{sec:supp_implementation}

The preceding sections are easier to interpret once the implementation continuity behind them is stated explicitly. The main compact public line does not keep changing its deployed inference architecture while the evidence accumulates. The base selective public model, the rigid-weighted refinement, and the four-seed geometry-consistency follow-up all stay inside the same compact 67,315-parameter residual-over-CV family. That continuity matters because it lets the appendix compare improvements as training-design changes rather than as moving-target architecture changes. The larger 93,754-parameter branch appears only in the imported phase-18 public transfer baseline, and the much larger DINOv2 branch appears only as a frozen visual sidecar rather than as the new public compact predictor.

\suppfigure[\textwidth]{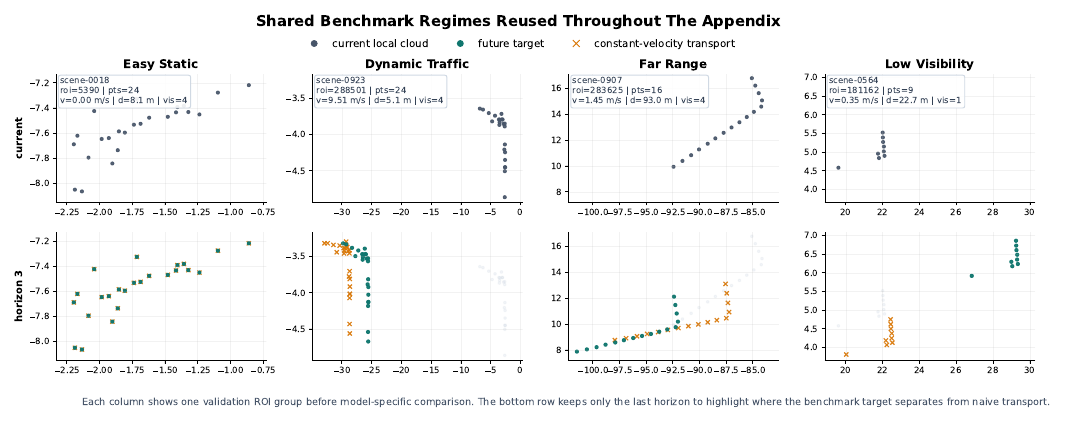}{Representative benchmark regimes reused by the same-benchmark follow-ups. Each column shows one validation ROI group under the shared protocol, first as the current local cloud and then at the last horizon where the benchmark target is compared against naive constant-velocity transport.}{fig:8}

\begin{supptable}{Accuracy/compute context for the external MTP baseline and public compact comparators.}{tab:16}
\footnotesize
\setlength{\tabcolsep}{3pt}
\begin{tabular}{@{}llcccp{2.7cm}@{}}
\toprule
Model & Family & Trainable Params & Frozen Params & Peak GPU MB & Timing Note \\
\midrule
External MTP & external & 11747946 & 0 & 1389.27 & train wall 23.4m; group pred 8.0s \\
Public rigid-weighted & compact & 67315 & 0 & 159.06 & best val step 2.53 ms \\
Public rigid+geometry & compact+geometry & 67315 & 0 & 159.11 & best val step 5.32 ms \\
DINOv2 ROI fusion & visual & 239603 & 304368640 & 502.71 & best val step 11.09 ms + frozen ROI cache \\
\bottomrule
\end{tabular}
\end{supptable}

The training progression on the public line is correspondingly clean. The base selective model already combines residual prediction, heteroscedastic uncertainty, gate supervision, and lightweight regularization inside the compact student. The rigid-weighted reference keeps that predictor family intact while changing how supervision is emphasized through horizon, rigid-disagreement, and speed-aware weighting. The geometry follow-up then adds one ROI-group geometry term and fine-tunes from the rigid-weighted checkpoint for only a short follow-up stage. That is why the strongest public result reads as a better-trained version of the same compact local sparse-geometry predictor rather than as an unrelated larger model that happens to win the table.

\subsection*{Detailed Rigid Weighting and Geometry Term}

The rigid-aware public reference uses a box-level rigid-motion prior in addition to the pointwise CV anchor. With tracked box center $c_{r,\tau}$, yaw $\theta_{r,\tau}$, recent box-center velocity $\bar{\mathbf{v}}_r$, and recent yaw rate $\bar{\omega}_r$,
\begin{equation}
\mathbf{b}_{r,j,h}^{\text{rigid}} = \mathbf{c}_{r,t} + h\,\bar{\mathbf{v}}_{r} + \mathbf{R}(\theta_{r,t} + h\,\bar{\omega}_{r})\,\mathbf{u}_{r,j}.
\label{eq:s1}
\end{equation}
The per-horizon disagreement and speed factors are
\begin{equation}
\begin{aligned}
\eta_{h} &= \frac{h-1}{K-1},\\
d_{r,j,h}^{rigid} &= \|\mathbf{b}_{r,j,h}^{rigid}-\mathbf{b}_{r,j,h}^{cv}\|_{2},\\
\xi_{r,j,h}^{rigid} &= \mathrm{clip}\!\left(\frac{d_{r,j,h}^{rigid}}{\epsilon_{w}+\frac{1}{K}\sum_{h'=1}^{K} d_{r,j,h'}^{rigid}}-1,\,0,\,2\right),\\
\xi_{r}^{speed} &= \mathrm{clip}(\|\mathbf{v}_{r}\|_{2},\,0,\,v_{\max}),
\end{aligned}
\label{eq:s2}
\end{equation}
and the final training weight is
\begin{equation}
w_{r,j,h} = \mathrm{clip}\Big((1+\lambda_{h}\eta_{h})(1+\lambda_{r}\xi_{r,j,h}^{rigid})(1+\lambda_{s}\xi_{r}^{speed}),\,1,\,w_{\max}\Big).
\label{eq:s3}
\end{equation}
The public implementation uses $v_{\max} = 2.5$, with $\epsilon_w > 0$ preventing the static-prior $0/0$ case.

For the geometry follow-up, let $S_{r,h}$ be the set of valid points from ROI group $r$ at horizon $h$ that are present in the batch. The centered predicted and target offsets are
\begin{equation}
\begin{aligned}
\bar{\hat{\mathbf{y}}}_{r,h} &= |S_{r,h}|^{-1}\sum_{j\in S_{r,h}}\hat{\mathbf{y}}_{r,j,h}, \quad \bar{\mathbf{y}}_{r,h} = |S_{r,h}|^{-1}\sum_{j\in S_{r,h}}\mathbf{y}_{r,j,h},\\
\hat{\mathbf{d}}_{r,j,h} &= \hat{\mathbf{y}}_{r,j,h}-\bar{\hat{\mathbf{y}}}_{r,h}, \quad \mathbf{d}_{r,j,h} = \mathbf{y}_{r,j,h}-\bar{\mathbf{y}}_{r,h}.
\end{aligned}
\label{eq:s4}
\end{equation}

\suppfigure[0.72\textwidth]{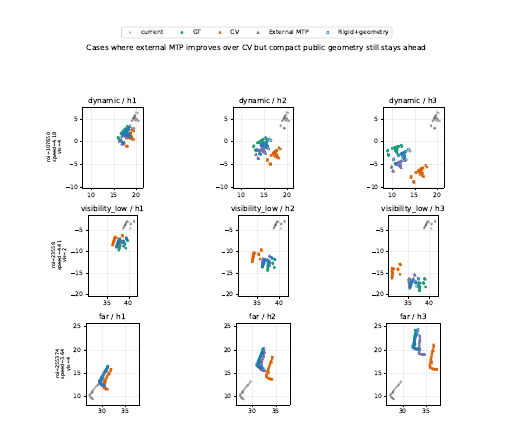}{Same-benchmark external MTP qualitative cases. The external baseline often improves over pure constant-velocity transport on motion-heavy ROIs, but it still does not close the gap to the strongest compact public internal models.}{fig:9}

The auxiliary geometry loss is
\begin{equation}
\mathcal{L}_{geom} = \frac{1}{Z_{geom}}\sum_{\substack{r,h\\|S_{r,h}|\geq P_{\min}}}\sum_{j\in S_{r,h}} w_{r,j,h}\,\rho_{\beta_{g}}(\hat{\mathbf{d}}_{r,j,h}-\mathbf{d}_{r,j,h}),
\label{eq:s5}
\end{equation}
with $P_{\min} = 3$. Groups with fewer valid points still contribute to pointwise losses but are skipped by $\mathcal{L}_{geom}$.

\begin{supptable}{Frozen DINOv2 ViT-L/14 cache-fusion appendix comparison on the public benchmark. Compact public rows are four-seed means $\pm$ std.}{tab:17}
\footnotesize
\setlength{\tabcolsep}{3pt}
\begin{tabular}{lcccccc}
\toprule
Model & Seeds & ADE & FDE & Dyn FDE & Far FDE & H3 ADE \\
\midrule
Public rigid-weighted & 4 & $0.2076\pm0.0003$ & $0.3235\pm0.0006$ & $0.8919\pm0.0016$ & $0.3604\pm0.0008$ & $0.3235\pm0.0006$ \\
Public rigid+geometry & 4 & $0.2067\pm0.0003$ & $0.3219\pm0.0005$ & $0.8887\pm0.0014$ & $0.3586\pm0.0008$ & $0.3219\pm0.0005$ \\
DINOv2 ViT-L cache fusion & 4 & $0.2072\pm0.0003$ & $0.3227\pm0.0005$ & $0.8887\pm0.0013$ & $0.3592\pm0.0007$ & $0.3227\pm0.0005$ \\
\bottomrule
\end{tabular}
\end{supptable}

\begin{supptable}{Accuracy/computation context for the appendix DINOv2 cache-fusion comparison.}{tab:18}
\small
\setlength{\tabcolsep}{4pt}
\begin{tabular}{lccccc}
\toprule
Model & Trainable & Frozen & Cache (h) & Train (s) & Full-val pred (s) \\
\midrule
Public rigid-weighted & 67,315 & 0 & 0.00 & $341.22\pm197.11$ & $0.2818\pm0.1779$ \\
Public rigid+geometry & 67,315 & 0 & 0.00 & $167.70\pm22.09$ & $0.4533\pm0.1322$ \\
DINOv2 cache fusion & 239,603 & 304,368,640 & 1.73 & $220.16\pm13.30$ & $25.9750\pm5.2338$ \\
\bottomrule
\end{tabular}
\end{supptable}

\suppfigure[0.72\textwidth]{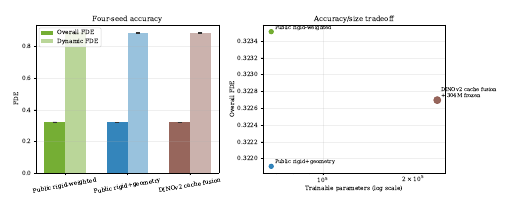}{Frozen DINOv2 ViT-L/14 cache-fusion tradeoff on the public benchmark. The visual branch is genuinely competitive and stably improves over the rigid-weighted reference, but its gain remains smaller than the geometry-consistency advantage and comes with a clear compute cost.}{fig:10}

\subsection*{Detailed Training Objective}

This subsection records the objective details compressed out of the main paper. Let $m_{r,j,h}$ be the validity mask and let $\rho_{\beta}(\cdot)$ denote elementwise Smooth-$L_{1}$. The residual and raw-residual terms are
\begin{equation}
\begin{aligned}
\mathcal{L}_{res} &= \frac{1}{Z_{res}}\sum_{r,j,h} m_{r,j,h} w_{r,j,h} \sum_{c\in\{x,y,z\}} \rho_{\beta_{1}}\big(\hat{\delta}_{r,j,h,c}^{n}-\delta_{r,j,h,c}^{\star,n}\big),\\
\mathcal{L}_{raw} &= \frac{1}{Z_{raw}}\sum_{r,j,h} m_{r,j,h} w_{r,j,h} \sum_{c\in\{x,y,z\}} \rho_{\beta_{1}}\big(\mu_{r,j,h,c}-\delta_{r,j,h,c}^{\star,n}\big).
\end{aligned}
\label{eq:s6}
\end{equation}
The heteroscedastic NLL is
\begin{equation}
\begin{aligned}
\mathcal{L}_{nll} = \frac{1}{Z_{nll}}\sum_{r,j,h}\frac{m_{r,j,h}w_{r,j,h}}{2}\sum_{c\in\{x,y,z\}}\Big[&\exp(-\ell_{r,j,h,c})\\
&\cdot\big(\hat{\delta}_{r,j,h,c}^{n}-\delta_{r,j,h,c}^{\star,n}\big)^{2} + \ell_{r,j,h,c}\Big].
\end{aligned}
\label{eq:s7}
\end{equation}

\begin{supptable}{Public ego-motion conditioning ablation on the compact public benchmark. All rows are four-seed means $\pm$ std.}{tab:19}
\footnotesize
\setlength{\tabcolsep}{3pt}
\begin{tabular}{lcccccc}
\toprule
Model & Seeds & ADE & FDE & Dyn FDE & Far FDE & H3 ADE \\
\midrule
Public selective & 4 & $0.2091\pm0.0003$ & $0.3262\pm0.0006$ & $0.9032\pm0.0020$ & $0.3634\pm0.0007$ & $0.3262\pm0.0006$ \\
Public selective + ego & 4 & $0.2052\pm0.0005$ & $0.3190\pm0.0010$ & $0.8922\pm0.0024$ & $0.3596\pm0.0009$ & $0.3190\pm0.0010$ \\
Public rigid-weighted & 4 & $0.2076\pm0.0003$ & $0.3235\pm0.0006$ & $0.8919\pm0.0016$ & $0.3604\pm0.0008$ & $0.3235\pm0.0006$ \\
Public rigid-weighted + ego & 4 & $0.2032\pm0.0003$ & $0.3154\pm0.0006$ & $0.8798\pm0.0021$ & $0.3561\pm0.0006$ & $0.3154\pm0.0006$ \\
\bottomrule
\end{tabular}
\end{supptable}

\begin{supptable}{Scaled-setting phase-19 robustness on seeds $\{42,7,13,21\}$. Lower is better.}{tab:20}
\small
\setlength{\tabcolsep}{5pt}
\begin{tabular}{lccccc}
\toprule
Model & Seeds & ADE $\downarrow$ & FDE $\downarrow$ & Dynamic FDE $\downarrow$ & h3 ADE $\downarrow$ \\
\midrule
Phase-17 robust mean & 4 & $0.0258\pm0.0001$ & $0.0302\pm0.0003$ & $0.0427\pm0.0006$ & $0.0302\pm0.0003$ \\
Phase-18 robust mean & 4 & $0.0250\pm0.0001$ & $0.0292\pm0.0002$ & $0.0417\pm0.0004$ & $0.0292\pm0.0002$ \\
Phase-19 robust mean & 4 & $0.0243\pm0.0001$ & $0.0283\pm0.0001$ & $0.0409\pm0.0003$ & $0.0283\pm0.0001$ \\
\bottomrule
\end{tabular}
\end{supptable}

\suppfigure[0.68\textwidth]{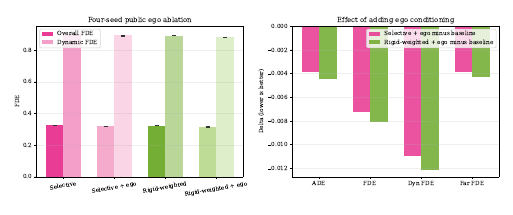}{Four-seed public ego-motion conditioning ablation. Explicit future ego deltas improve both compact public branches, with the strongest gain appearing on the rigid-weighted line.}{fig:11}

For calibration, the predicted normalized scale is matched to realized normalized residual error:
\begin{equation}
\begin{aligned}
\sigma_{r,j,h} &= \left\|\exp\!\left(\tfrac{1}{2}\boldsymbol{\ell}_{r,j,h}\right)\right\|_{2},\\
\varepsilon_{r,j,h} &= \left\|\hat{\boldsymbol{\delta}}_{r,j,h}^{n}-\boldsymbol{\delta}_{r,j,h}^{\star,n}\right\|_{2},
\end{aligned}
\label{eq:s8}
\end{equation}
\begin{equation}
\mathcal{L}_{cal} = \frac{1}{Z_{cal}}\sum_{r,j,h} m_{r,j,h}w_{r,j,h}\,\rho_{\beta_{cal}}(\sigma_{r,j,h}-\varepsilon_{r,j,h}).
\label{eq:s9}
\end{equation}
Velocity consistency is imposed after decoding final future coordinates:
\begin{equation}
\begin{aligned}
\mathcal{L}_{vel} = \frac{1}{Z_{vel}}\sum_{r,j}\sum_{h=2}^{K} m_{r,j,h-1}m_{r,j,h}\Big\|&\big(\hat{\mathbf{y}}_{r,j,h}-\hat{\mathbf{y}}_{r,j,h-1}\big)\\
&-\big(\mathbf{y}_{r,j,h}-\mathbf{y}_{r,j,h-1}\big)\Big\|_{1}.
\end{aligned}
\label{eq:s10}
\end{equation}
The gate target measures normalized improvement of the raw residual branch over the CV anchor:
\begin{equation}
\begin{aligned}
e_{r,j,h}^{raw} &= \|\boldsymbol{\mu}_{r,j,h}-\boldsymbol{\delta}_{r,j,h}^{\star,n}\|_{2},\\
e_{r,j,h}^{cv} &= \|\boldsymbol{\delta}_{r,j,h}^{\star,n}\|_{2},
\end{aligned}
\label{eq:s11}
\end{equation}
\begin{equation}
q_{r,j,h} = \mathrm{clip}\!\left(\frac{\max(e_{r,j,h}^{cv}-e_{r,j,h}^{raw},0)}{\max(e_{r,j,h}^{cv}+e_{r,j,h}^{raw},\tau_{g})},\,0,\,1\right).
\label{eq:s12}
\end{equation}

\suppfigure[0.78\textwidth]{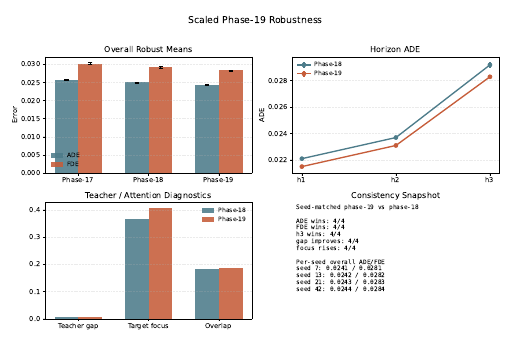}{Scaled-setting robustness-backed phase progression. The new phase-19 four-seed layer preserves the compact-family continuity of the scaled line while showing that the later horizon-aware target is not only a one-seed positive signal.}{fig:12}

The gate and sparsity losses are
\begin{equation}
\begin{aligned}
\mathcal{L}_{gate} &= \frac{1}{Z_{gate}}\sum_{r,j,h} m_{r,j,h}w_{r,j,h}\,\mathrm{BCE}(g_{r,j,h},q_{r,j,h}),\\
\mathcal{L}_{sp} &= \frac{1}{Z_{sp}}\sum_{r,j,h} m_{r,j,h}g_{r,j,h}.
\end{aligned}
\label{eq:s13}
\end{equation}
The normalizers $Z_{res}$, $Z_{raw}$, $Z_{nll}$, $Z_{cal}$, $Z_{vel}$, $Z_{gate}$, $Z_{sp}$, and $Z_{geom}$ divide by the corresponding number of valid weighted coordinates or horizons. Rigid-aware weights are applied to regression, calibration, and gate losses; the geometry term is enabled only for the geometry-consistency follow-up.

\subsection*{Causal Interface and Normalization}

\suppfigure[\textwidth]{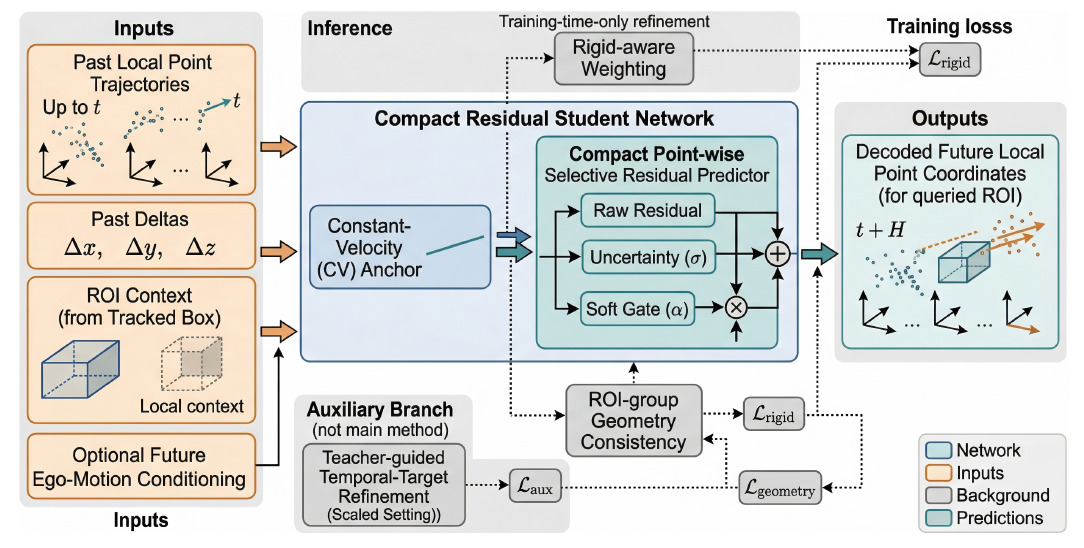}{Method overview for the compact residual-over-CV reference family. The deployed inference path predicts residual corrections over the pointwise CV prior, while rigid-aware weighting and ROI-group geometry consistency are training-only refinements.}{fig:13}

The compact no-ego rows use a deliberately narrow inference interface. The input tensor contains the annotation-proxy history of the current ROI-local points, their past deltas, current box size, and a current box-center velocity computed from current and earlier annotation poses. It does not contain future object poses, future LiDAR, future boxes, or a teacher prediction. Future annotation poses enter only through the supervised target and validation metric. The appendix-only ego branch is the exception by design: it adds future ego-pose deltas as a planner-style conditioning signal and is labeled separately wherever it is reported.

All compact public rows use the same affine normalization convention. Input histories, deltas, ROI context, optional ego deltas, and target residuals are normalized with statistics fit on the training split and then frozen for validation and all seeds. The model predicts normalized residuals over the pointwise constant-velocity prior, then decodes them back to metric xyz coordinates before ADE/FDE, Chamfer, velocity consistency, and geometry diagnostics are computed. This is important because the reported gains should be interpreted as improvements over the same metric-space CV anchor, not as artifacts of changing coordinate scales across variants.

\subsection*{Architecture, Sampling, and Selection}

The deployed compact network is a point-wise multilayer perceptron with a shared trunk and three lightweight heads: residual mean, log-variance, and gate. The gate head receives the shared hidden state together with the per-horizon raw residual, residual magnitude, and mean log-variance, matching the main-paper equations. ROI grouping is not used as an inference-time message-passing mechanism. It is used for bookkeeping, metric aggregation, paired bootstrap, and the optional geometry-consistency training term. For the geometry follow-up, the loss is evaluated only for ROI-horizon groups that survive batching with at least $P_{min} = 3$ valid points; otherwise the group contributes to the ordinary point-wise losses but not to $L_{geom}$.

For reproducibility, the release artifact should include a machine-readable config for every paper-facing row. At minimum this config must record the loss weights $\lambda_{l1}, \lambda_{raw}, \lambda_{nll}, \lambda_{cal}, \lambda_{vel}, \lambda_{gate}, \lambda_{sp}, \lambda_{geom}$, the weighting parameters $\lambda_{h}, \lambda_{r}, \lambda_{s}, w_{max}, v_{max}, \epsilon_{w}$, Smooth-$L_{1}$ transitions $\beta_{1}, \beta_{cal}, \beta_{g}$, the gate floor $\tau_{g}$, model widths, optimizer, learning rate schedule, batch construction, epoch budget, checkpoint-selection rule, and random seed. The paper-facing compact aggregates use seeds 42, 7, 13, 21. These items are treated as part of the reproducible benchmark artifact rather than as optional prose details.

The same-benchmark follow-up branches clarify the boundary of that compact story rather than blur it. The DINOv2 cache-fusion branch adds real visual context through a frozen ViT-L/14 ROI cache and a larger but still lightweight trainable fusion head~\citep{oquab2023dinov2}. It is interesting precisely because it stays on the same public benchmark while testing whether appearance cues can help beyond sparse local geometry alone. The external MTP adaptation plays a different role. It is not part of the compact-family progression at all, but an imported same-benchmark comparator in the MultiPath line~\citep{chai2020multipath,varadarajan2022multipathpp} that helps show the benchmark can support a serious external baseline without changing its scope. The ego-conditioning branch is cleaner still: it keeps the same compact public family and changes only whether explicit future ego-motion deltas are exposed as an additional conditioning signal. Its positive appendix result is informative partly because it isolates that interface change inside an otherwise stable compact family.

The scaled auxiliary line preserves the same design philosophy. It is separate from the public benchmark and should stay separate numerically, but it follows the same compact residual-over-CV logic and uses training-design refinements rather than brute-force backbone expansion as its main engine of improvement. Taken together, these implementation details make the appendix evidence easier to trust. The gains are mostly attributable to compact modeling and supervision choices within a stable task boundary, not to repeated shifts in benchmark semantics or deployed model scale. With that continuity in place, the qualitative section can be read as an interpretation of one stable family rather than a collage of unrelated models.

\section{Qualitative Analysis and Failure Modes}
\label{sec:supp_qualitative}

With the quantitative and implementation story in place, the qualitative evidence becomes easier to read in the right register. It is most useful as an explanation of the earlier sections rather than as a substitute for them. Across the saved public cases, the easiest near-static examples are exactly where one would expect the kinematic prior to remain strong. In those cases the best compact models do not radically change the future geometry, but instead tighten local point placement and preserve a cleaner short-horizon shape. That is consistent with the modest margins on the easiest slices of the benchmark and with the larger role played by the harder dynamic and long-horizon views in Section~\ref{sec:experiments}.

Figure 14 is helpful at this point because it shows those benchmark regimes before any stronger model-specific story is layered on top. The easy static row makes clear why constant-velocity transport can remain competitive on the simplest ROI groups: once the local point support is clean and the motion is minimal, the benchmark target itself barely separates from naive transport. The dynamic-traffic and low-visibility rows show the opposite regime. There the target remains local and sparse, but the later horizons already drift away from constant velocity in a way that is visually obvious even before one compares multiple learned predictors. That is the qualitative benchmark difficulty pattern that the later public gains are actually exploiting.

\suppfigure[\textwidth]{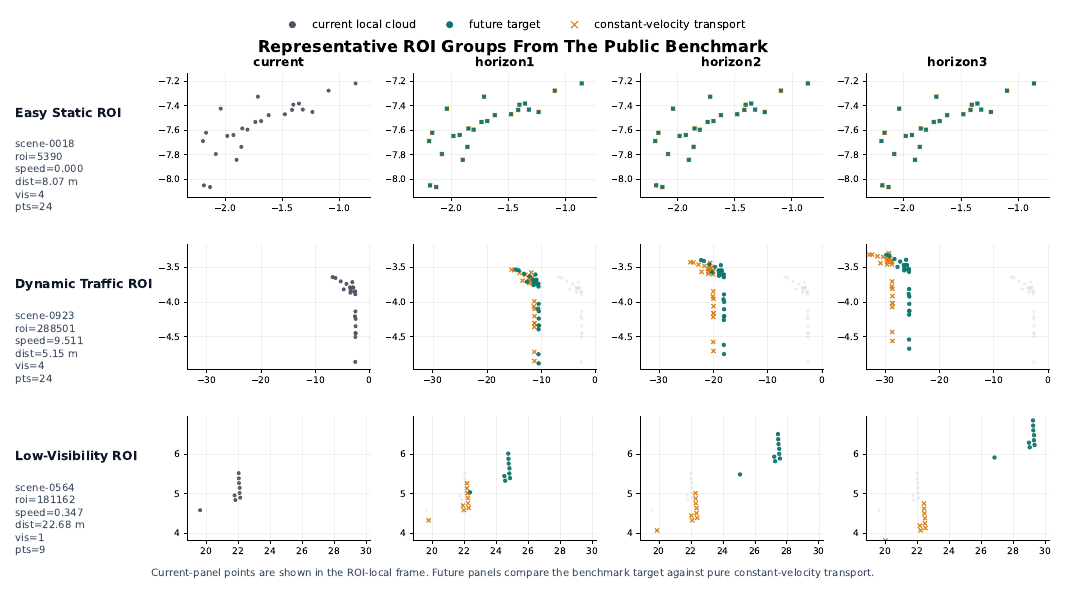}{Representative benchmark ROI groups before model-specific comparison. Easy static cases remain close to constant-velocity transport, whereas dynamic and low-visibility cases show the short-horizon local target separating from naive transport more clearly.}{fig:14}

The more informative qualitative gains appear in dynamic traffic. There, the compact public models more often correct the displacement drift that accumulates under pure constant-velocity transport while still preserving a plausible local point structure. Figure 15 is included for that reason. The geometry-centered public cases are especially helpful because the benefit is not only a center shift. It is also a small but visible improvement in how the local point cloud stays organized across the short horizon. This is the qualitative analogue of the coherence table in Section~\ref{sec:experiments}, which showed that the geometry follow-up improves translation-invariant shape metrics as well as the ordinary ADE/FDE ranking.

\suppfigure[0.72\textwidth]{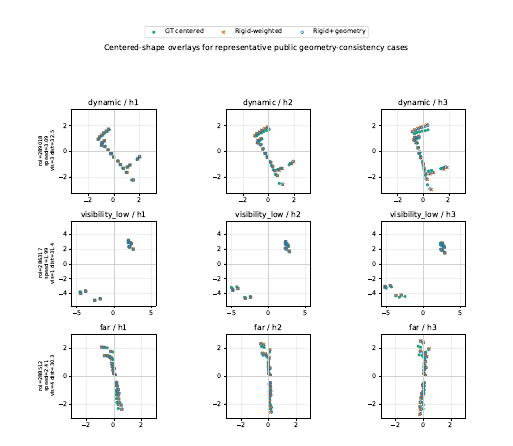}{Representative geometry-coherence cases from the four-seed public compact line. The main visual difference is not a dramatic center jump, but a cleaner preservation of local point structure on harder ROI groups.}{fig:15}

The external MTP cases in Figure 9 reinforce the same ranking from another perspective. They show that the imported external baseline can indeed outperform pure constant-velocity transport on some motion-heavy ROIs, which is why it deserves to stay in the appendix as a real same-benchmark comparator. At the same time, those cases also make clear why the compact public family remains stronger overall. The compact models tend to preserve the ROI-local geometry more consistently once the motion prior begins to fail, whereas the external baseline still leaves a larger residual gap on the same difficult examples.

The remaining failures follow a stable pattern, and it is helpful to separate predictor limitations from benchmark limitations. Abrupt intent changes remain difficult because the compact family only sees a short local history and the target horizon is deliberately short. Very sparse ROIs can leave too little local geometry to anchor a confident future shape, even when the center motion is broadly correct. Tracked-box yaw and extent noise can also distort both the rigid prior and the rigidly propagated target, which makes some errors partly supervisory rather than purely predictive. Finally, the benchmark target itself cannot represent genuine non-rigid deformation or articulation within the ROI, because the target is built by rigidly carrying the current local point set through tracked future box poses. Some failure cases therefore reveal the predictor's current limits, while others reveal the price of keeping the benchmark controlled, local, and sparse rather than expanding it into a denser future-scene problem.

These limitations are part of the task definition rather than a post-hoc caveat. The benchmark target is a reproducible local sparse proxy, but it is not a dense non-rigid future reconstruction target and cannot capture changing visibility, articulation, or newly visible surfaces. The MTP adaptation is likewise intentionally modest in scope and should not be read as the most competitive possible external forecast baseline. These boundaries do not negate the paper claim; they define it: compact ROI-local sparse proxy prediction under a short-horizon rigid annotation target.

These qualitative patterns are exactly why the paper keeps its language narrow. The learned models help most when local geometry and simple motion transport diverge, and the geometry follow-up improves local shape consistency in a visible but not theatrical way. That is strong evidence for ROI-query local sparse future 3D prediction. It is not evidence that the current system solves dense future geometry, full-scene dynamics, or non-rigid future reconstruction. Those same boundaries also determine what should be packaged for a reader who wants to reproduce or audit the claim, which leads directly to the final section.

\section{Reproducibility, Scope, and Artifact Notes}
\label{sec:supp_repro}

The final appendix section turns the continuity developed above into a concrete reproducibility statement. The evidence is easiest to audit because it is built as a layered extension of one stable protocol rather than as a series of disconnected benchmark changes. The same public ROI-query local sparse future 3D benchmark underlies the main table, the paired bootstrap pass, the four-seed compact robustness layer, the geometry follow-up, the horizon and hard-slice analyses, the stratified appendix tables, the geometry-coherence diagnostics, the external MTP comparison, and the DINO cache-fusion follow-up. The scaled phase-19 robustness result belongs to a separate auxiliary line, but it follows the same archive discipline of fixing the protocol first and then adding a later robustness layer before promoting a new result. That layered structure is part of the reason the paper's claims remain auditable rather than merely optimistic.

\suppfigure[0.86\textwidth]{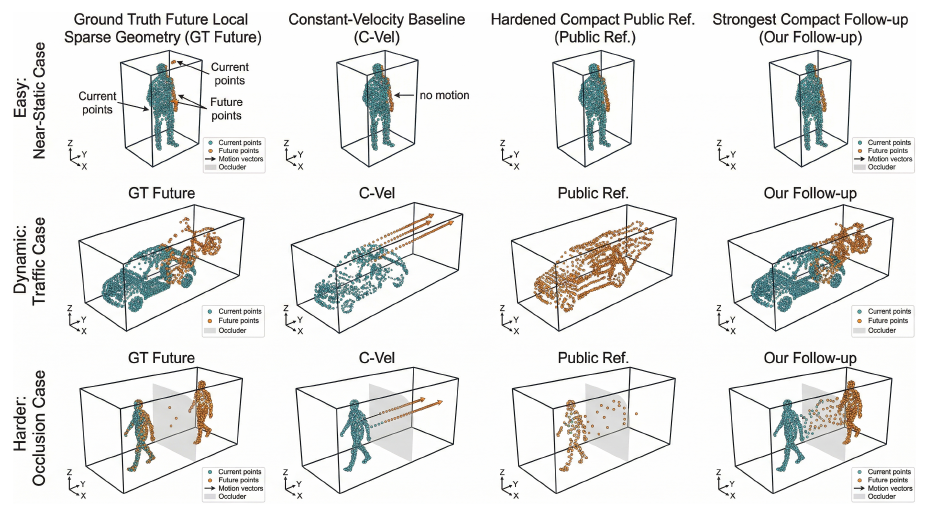}{Representative prediction comparison moved from the main paper. The figure compares constant velocity, the rigid-weighted compact reference, and the geometry-consistency follow-up against the rigid proxy target across easier and harder ROI groups.}{fig:16}

We separate the paper artifact from a complete reproducibility release. The paper artifact contains the TeX sources, PDFs, generated table snippets, and generated figures needed to inspect the written evidence. It should not be read as a complete code-and-demo release. A complete external verification bundle should include the benchmark generator from nuScenes metadata, scene and ROI split manifests, sample/token lists, model configs, training and evaluation runners, checkpoint-selection rules, generated metrics JSON and CSV files, robustness and significance aggregates, saved prediction packs used for the appendix analyses, and the scripts that turn those outputs into the paper tables and figures. That package would be enough for a careful reader to reconstruct the quantitative story without needing to reinterpret the task itself, while keeping the emphasis on a reproducible benchmark-and-model evidence trail rather than on a broad release claim about future-scene modeling.

The artifact boundary follows the same logic. A reproducer needs the train/validation scene split, ROI filtering rules, normalization statistics, exact loss weights, checkpoint selection, and seeds; those are artifact requirements, not new scientific claims. Conversely, deployment claims would require tracker-noise input, online ROI proposal, future ego-plan availability assumptions, and downstream planning evaluation. Those are left as future benchmark layers so that the present result remains tied to the rigid annotation proxy.

The seed bookkeeping is similarly simple once it is made explicit. The main public compact robustness layer uses seeds 42, 7, 13, 21, the DINO cache-fusion appendix uses the same seed set, the public ego-conditioning ablation uses the same seed set, and the scaled phase-19 robustness layer also uses 42, 7, 13, 21. This consistency is not only convenient. It keeps the appendix comparisons easier to interpret because the public and auxiliary robustness stories do not keep changing their multi-seed support sets. The public ego-conditioning result is now fully integrated on top of the same evidence discipline. It should still be read as an appendix-level ablation rather than as a silent replacement of the already established no-extra-future-conditioning public compact conclusion, because it changes the conditioning interface while leaving the evaluation protocol fixed.

Reporting should also preserve the distinction between point-weighted aggregate metrics and ROI-group support. Point-weighted ADE/FDE measure the target the model is trained to predict, while paired ROI-group intervals guard against overstating evidence by treating many points from one ROI as independent scenes. The paper reports both where it matters most: headline compact improvements, dynamic slices, and hard comparisons against kinematic anchors. Future benchmark extensions should keep this dual reporting even if they replace the compact model with a larger transformer, a direct box forecaster, or a scene-flow-style adaptation.

That final point returns to the main scope boundary of the whole paper. The benchmark and all appendix follow-ups study ROI-query local sparse future 3D prediction. They do not supervise dense future geometry, occupancy, or a full world model. The appendix is strongest when it repeats that boundary rather than tries to soften it. Reproducibility here is valuable precisely because the problem is narrow, explicit, and stable enough to support honest same-protocol comparisons. Read back against Section~\ref{sec:problem}, the appendix therefore closes where it began: with one bounded task, one stable protocol, and a deeper layer of evidence rather than a broader claim.


\end{document}